\pdfoutput=1
\documentclass[letterpaper]{article} 
\usepackage{aaai2027}
\nocopyright
\usepackage[hyphens]{url}  
\usepackage{graphicx} 
\usepackage{natbib}  
\usepackage{caption} 
\usepackage{algorithm}
\usepackage{algorithmic}

\usepackage{amsmath}
\usepackage{amssymb}
\usepackage{amsthm}

\newtheorem{theorem}{Theorem}
\newtheorem{proposition}{Proposition}
\newtheorem{lemma}{Lemma}
\newtheorem{corollary}{Corollary}
\theoremstyle{definition}
\newtheorem{definition}{Definition}
\theoremstyle{plain}

\usepackage{newfloat}
\usepackage{listings}
\DeclareCaptionStyle{ruled}{labelfont=normalfont,labelsep=colon,strut=off} 
\floatstyle{ruled}
\newfloat{listing}{tb}{lst}{}
\floatname{listing}{Listing}

\usepackage{booktabs}
\usepackage{makecell}
\usepackage{multirow}

\title{RuleReveal: Deployment-Aware Diagnostic Benchmarks for Decision Agents}
\author{
    Wichinpong Park Sinchaisri\textsuperscript{\rm 1,*},
   Nicholas Chen\textsuperscript{\rm 2},
   Jiaming Guan\textsuperscript{\rm 2}
}
\affiliations{
    \textsuperscript{\rm 1}Haas School of Business\\
    \textsuperscript{\rm 2}Department of Electrical Engineering and Computer Sciences\\
    University of California, Berkeley\\
    Berkeley, CA 94720 USA\\
    \textsuperscript{\rm *}Corresponding author: parksinchaisri@berkeley.edu\\
    nchen06@berkeley.edu, jiamingg@berkeley.edu
}

\begin{document}

\maketitle

\begin{abstract}
Identical losses on individual tests can conceal differences in how agents make decisions. Two schedulers can meet every deadline by doing jobs in different orders, yet only one may still do so when deadlines tighten. We study how to select a small, fixed benchmark that reveals such differences. RuleReveal weights pairs of reference agents by how often their actions differ on the intended workload. A suite is $\epsilon$-diagnostic precisely when it distinguishes every pair whose disagreement rate exceeds $\epsilon$. Greedy selection covers at least $1-1/e$ of the pair weight an optimal suite of the same size could distinguish. In subset selection and scheduling, eight of 500 test menus separated pairs accounting for over $99.9\%$ of the sampled disagreement weight among 122 reference agents per domain. For held-out linear and threshold variants, choices on those menus predicted average loss relative to the best feasible action with baseline mean absolute error below $0.003$ in both domains. For these agents, weighting modestly reduced prediction error under shift relative to unweighted coverage, with no clear gain at baseline. Including outside-family agents favored unweighted coverage under the primary tie rule. For familiar agents at baseline, per-menu regrets predicted about as well as actions on the same tests. Observing choices reveals which tests distinguish agents even when their losses agree.
\end{abstract}

\begin{links}
    \link{Code}{https://github.com/bobalabx/rule-reveal-AAAI-2027}
\end{links}

\section{Introduction}\label{sec:introduction}
Suppose a consulting firm wants to use past workdays to test each new version of its scheduling software. At 9 a.m., an analyst has a two-hour request due at noon and a one-hour request due at the end of the day. One version starts with the shorter request and the other with the earlier deadline. Both requests meet their deadlines under either schedule. If the noon deadline moves to 11 a.m., only the deadline-first version still meets both. Counting late requests on the original day would miss the difference in job order.

The firm can study familiar programs on many workdays but wants only a few tests for each future release. A second day that reveals the same difference adds little unless it also distinguishes programs that have agreed on every test so far. Distinguishing those programs matters most when they often choose differently on the work ahead. The same problem arises when evaluators choose a short, reusable suite for agents whose actions they can observe, as in interactive environments, tool use, and combinatorial optimization \citep{liu2024agentbench,yao2024taubench,sun2026cobench}.

For a library of reference agents, the \emph{diagnostic radius} measures the largest deployment disagreement between agents that agree on every selected test. A suite keeps its radius within a tolerance exactly when it separates every pair above that tolerance. RuleReveal weights pairs by their disagreement frequency on a sample of the workload. Each pair counts once, on the first test that separates it. For general pair weights, maximizing coverage at a fixed budget is NP-hard, and greedy selection attains at least $1-1/e$ of the optimum.

We study subset selection, where an agent chooses items subject to a capacity limit, and scheduling. In each domain, eight of 500 tests distinguish pairs accounting for over $99.9\%$ of the total disagreement weight among 122 reference agents. For pairs agreeing on all eight, the maximum baseline disagreement is $10.1\%$ in subset selection and $6.8\%$ in scheduling. With the candidate banks fixed, RuleReveal changes five of its eight subset-selection tests when items become riskier and keeps the same eight scheduling tests when deadlines tighten.

To predict a new agent's performance, we match its test choices (its \emph{response signature}) to the closest references and average their mean deployment regrets (losses relative to the best feasible action). For held-out linear and threshold variants, baseline mean absolute error is $0.0025$ in subset selection and $0.0012$ in scheduling. Per-test regrets give similar errors on the same suite. Under shift, weighting modestly improves on unweighted coverage for these agents.

In both domains, excluding a family of rules from the library raises baseline prediction error for agents in that family more than removing the same number of rules at random. A short benchmark can distinguish familiar rules even when those rules offer a poor guide to a new agent's performance.

\section{Related Work}\label{sec:related}

\paragraph{Behavioral evaluation of decision agents.}
Models with similar accuracy can disagree on individual inputs \citep{marx2020predictive,hsu2022rashomon,watsondaniels2023probabilistic,black2022model}, and systems with similar validation performance can diverge after deployment \citep{damour2022underspecification}. Behavioral tests and contrast sets probe responses to targeted or minimally perturbed inputs and reveal failures that held-out accuracy conceals \citep{ribeiro2020checklist,gardner2020contrast}. \citet{bastani2026improving} use decision traces and an optimized policy to identify interpretable tips for improving human decisions. We ask how an evaluator with a limited test budget can distinguish policies whose behavior differs on the anticipated workload.

\paragraph{Efficient benchmark selection.}
Efficient evaluation methods differ in what a smaller test set is intended to preserve. RPOSST composes tests for policy selection \citep{morrill2023composing}, while active testing estimates unobserved performance \citep{kossen2021active,anwar2025efficient,li2025activeevaluation} and reusable suites evaluate reinforcement-learning policies on a common set of tests \citep{betten2025reusable}. Other methods preserve scores, rankings, or latent ability estimates \citep{maiapolo2024tiny,vivek2024anchor,kipnis2025metabench,yao2026coresets}, or exploit transferability across tasks \citep{zhao2025bento}. How well scores transfer depends in part on how closely future models resemble those used in design \citep{zhang2025benchmark}. Our score-profile coreset tests the value of selecting menus from reference regrets. A direct empirical comparison with RPOSST, tinyBenchmarks, or BenTo remains open.

\paragraph{Test selection and identification.}
Once deployment distances and menu responses are fixed, budgeted selection is a weighted maximum coverage problem, and finding the smallest suite that separates every pair above a threshold is a test-cover problem \citep{moret1985minimizing,halldorsson2001approximability,debontridder2003approximation,feige1998threshold}. Submodular information selection likewise allows the cost of confusing two hypotheses to vary across pairs \citep{bhargav2024submodular}. Whereas adaptive identification chooses each test after observing earlier responses \citep{dasgupta2004analysis,golovin2010nearoptimal,javdani2014near,golovin2011adaptive,chen2017nearoptimal}, a reusable benchmark assigns the same menus to every agent. Comparing or learning latent objectives requires a different formulation \citep{gleave2021quantifying,skalse2024starc,ellis2024generalized,tatli2024learning}, although machine teaching for inverse reinforcement learning also selects informative demonstrations through a reduction to set cover \citep{brown2019machine}. Here the evaluator needs only the actions and task losses of fixed agents.

\paragraph{Prediction beyond the reference library.}
Selective predictors can abstain on inputs for which prediction is difficult \citep{chow1970optimum,elyaniv2010foundations,geifman2017selective}. We study whether disagreement with the closest reference identifies agents with large prediction errors.

\section{Diagnostic Benchmark Design}\label{sec:model}

\subsection{Decision agents, menus, and deployment distance}

In the consulting example, a menu is a day's requests, an action a feasible schedule, and a possible loss the fraction of late requests. The evaluator observes actions and losses without access to a program's internal objective. Let $\Pi=\{\pi_1,\ldots,\pi_L\}$ be a library of $L\ge2$ deterministic agents with design weights $p_i>0$ summing to one. Each menu $m$ has a finite feasible set $\mathcal A(m)$ and loss $\ell_m(a)\in[0,1]$. Agent $i$ chooses $a_i(m)=\pi_i(m)$, while an oracle action $a^\star(m)$ minimizes loss. The difference
\begin{equation}
 r_i(m)=\ell_m(a_i(m))-\ell_m(a^\star(m))
 \label{eq:agent-regret}
\end{equation}
is the resulting oracle-relative regret. Agents follow a fixed tie rule. We examine sensitivity to this rule below.

The candidate menus form a finite bank $\mathcal M_{\mathrm{test}}$, and deployment menus follow a target distribution $\nu$ over $\mathcal M_{\mathrm{dep}}$. The supports may differ. We measure dissimilarity on a deployment menu by either action disagreement, $\rho_m(i,j)=\mathbf 1\{a_i(m)\neq a_j(m)\}$, or regret distance, $\rho_m(i,j)=|r_i(m)-r_j(m)|$. Averaging gives the deployment distance
\begin{equation}
 D_{ij}=\mathbb E_{m\sim\nu}[\rho_m(i,j)].
 \label{eq:deployment-distance}
\end{equation}
Identical actions incur the same loss, and regrets lie in $[0,1]$. Hence $|r_i(m)-r_j(m)|\leq\mathbf 1\{a_i(m)\neq a_j(m)\}$ on each menu, which implies $D^{\mathrm{reg}}_{ij}\le D^{\mathrm{act}}_{ij}$.

\subsection{Diagnostic signatures and guarantees}

For $S\subseteq\mathcal M_{\mathrm{test}}$, fix the candidate-bank ordering and define agent $i$'s response signature $\sigma_S(i)=\big(a_i(m):m\in S\big)$. Two agents have the same signature when they choose the same action on every selected menu. The evaluator asks how different those agents could still be on the expected workload.

\begin{definition}[$\epsilon$-diagnostic benchmark]\label{def:epsilon-diagnostic}
A set $S$ is $\epsilon$-diagnostic for $\Pi$ under $\nu$ if
\begin{equation}
 \max_{j:\sigma_S(j)=\sigma_S(i)}D_{ij}\le \epsilon
 \qquad\text{for every }i\in[L].
 \label{eq:epsilon-diagnostic}
\end{equation}
\end{definition}

The largest deployment distance between reference agents with the same signature is the suite's \emph{diagnostic radius}, $\epsilon(S)=\max_{i<j:\,\sigma_S(i)=\sigma_S(j)}D_{ij}$. We set the radius to zero if every signature is unique. It is the smallest tolerance for which the suite satisfies the definition.

\begin{proposition}[Pairwise characterization]\label{prop:pairwise-characterization}
A menu set $S$ is $\epsilon$-diagnostic if and only if every pair $(i,j)$ with $D_{ij}>\epsilon$ is separated by at least one selected menu, that is, $a_i(m)\neq a_j(m)$ for some $m\in S$.
\end{proposition}

The tolerance also bounds the gap in mean regret between references with the same signature.

\begin{corollary}[Deployment-regret prediction]\label{cor:regret-prediction}
For either action disagreement or regret distance, let $\bar r_i=\mathbb E_{m\sim\nu}[r_i(m)]$. If $S$ is $\epsilon$-diagnostic and $\sigma_S(i)=\sigma_S(j)$, then $|\bar r_i-\bar r_j|\le D_{ij}\le\epsilon$.
\end{corollary}

\subsection{What scalar scores can conceal}

Even a separate score on every test can conceal differences in the choices that produced it.

\begin{proposition}[Tight score-equivalence gap]\label{prop:score-gap}
For every $B\ge1$, there exist two linear decision agents, $B$ test menus, and a deployment menu such that the agents have identical oracle-relative regret on every test menu, yet their deployment regrets differ by the full normalized range of one. Their action signatures on the test menus are distinct.
\end{proposition}

Scores can also conceal which test to select. In a separate construction (supplement), among $M$ menus with the same reference regrets, only one reveals a difference in actions. Given one test, a deterministic selector that sees only regrets misses that menu in at least $M-1$ of $M$ relabelings. A selector observing the actions can identify it.

\subsection{Deployment-weighted benchmark selection}

Suppose reference rules 1 and 2 disagree on $2\%$ of deployment cases, while rule 3 disagrees with each on $40\%$. One candidate test singles out rule 1 and another singles out rule 3. Either distinguishes two pairs. With equal priors, the second test resolves both $40\%$ disagreements and leaves only the $2\%$ pair unresolved. Counting separated pairs alone gives the two tests equal value.

Let $w_{ij}\ge0$ denote the value of separating pair $(i,j)$. Our deployment-grounded specification is
\begin{equation}
 w_{ij}=p_ip_jg(D_{ij}),\qquad i<j,
 \label{eq:pair-weight}
\end{equation}
where $g:[0,1]\to\mathbb R_+$ is nondecreasing and $g(0)=0$. Threshold weights $g(d)=\mathbf 1\{d>\epsilon\}$ encode the exact diagnostic requirement; graded weights $g(d)=d$ continuously prioritize pairs that differ more in deployment.

For $S\subseteq\mathcal M_{\mathrm{test}}$, define diagnostic value and residual ambiguity by
\begin{align}
 F(S)&=\sum_{i<j}w_{ij}\mathbf 1\!\left\{\exists m\in S:a_i(m)\neq a_j(m)\right\},
 \label{eq:diagnostic-objective}\\
 A(S)&=\sum_{i<j}w_{ij}\mathbf 1\{\sigma_S(i)=\sigma_S(j)\}.
 \label{eq:residual-ambiguity}
\end{align}
Then $F(S)=A(\varnothing)-A(S)$, and under a menu budget $B$ the design problem is
\begin{equation}
 S_B^\star\in\operatorname*{arg\,max}_{S\subseteq\mathcal M_{\mathrm{test}}:\,|S|\le B}F(S).
 \label{eq:benchmark-design}
\end{equation}
Each pair contributes weight the first time a selected menu separates it. With threshold weights and positive priors, covering all positive weight is equivalent to $\epsilon$-diagnosis. With graded weights, a suite may resolve nearly all the weight and still leave a distant pair indistinguishable. A larger budget cannot help if no candidate separates that pair.

\begin{theorem}[Submodular diagnostic value]\label{thm:submodular}
The function $F$ is normalized, monotone, and submodular. Under $|S|\le B$, greedy selection returns $S_G$ satisfying
\begin{equation}
 F(S_G)\ge(1-1/e)\max_{|S|\le B}F(S).
 \label{eq:greedy-guarantee}
\end{equation}
\end{theorem}

A menu can add weight only for pairs that earlier tests have yet to distinguish. This diminishing return gives the classical greedy guarantee for the weight covered at a fixed budget \citep{nemhauser1978analysis}.

\begin{theorem}[Computational hardness]\label{thm:hardness}
For general nonnegative pair weights, maximizing $F(S)$ subject to $|S|\le B$ is NP-hard, and for every $\delta>0$ no polynomial-time algorithm attains a $(1-1/e+\delta)$-approximation unless $\mathrm P=\mathrm{NP}$. Finding the smallest menu set that separates every positively weighted pair is also NP-hard, even for deterministic agents and binary-action menus.
\end{theorem}

The reduction embeds weighted maximum coverage and set cover, with the approximation threshold inherited from Max $k$-Cover \citep{feige1998threshold}. The result allows general nonnegative pair weights. A particular deployment model may restrict those weights enough to admit a stronger guarantee.

\subsection{RuleReveal and estimated deployment relevance}

Starting from an empty suite, RuleReveal adds the menu that covers the most remaining pair weight until it reaches the budget or no positive gain remains. Profiling $L$ references on $M$ candidate and $n$ deployment menus requires $L(M+n)$ agent-menu evaluations for one target. Each later agent answers at most $B$ selected menus. Given the profiles, direct greedy selection costs $O(B|\mathcal M_{\mathrm{test}}|L^2)$. The code includes bitset and lazy-greedy implementations. See the supplement for pseudocode and an exact-optimization check.

For $n$ i.i.d. deployment menus, Hoeffding's inequality \citep{hoeffding1963probability} and a union bound over reference pairs give, with probability at least $1-\delta$,
\begin{equation}
 \max_{i<j}|\widehat D_{ij}-D_{ij}|
 \le
 \eta_n(\delta)
 :=\sqrt{\frac{\log(2\binom{L}{2}/\delta)}{2n}}.
 \label{eq:uniform-distance-summary}
\end{equation}
If $g$ is $K_g$-Lipschitz and $\widehat S_G$ is greedy using the empirical weights, this uniform error yields the population guarantee
\begin{equation}
 F(\widehat S_G)
 \ge (1-1/e)F(S_B^\star)
 -\frac{2-1/e}{2}K_g\eta_n(\delta).
 \label{eq:empirical-greedy-summary}
\end{equation}
Several menus may separate the same pairs. The bound controls the value retained even when the selected menus change. At $n=1{,}000$, $L=122$, and $\delta=0.05$, the additive term rounds to $0.065$ for $g(d)=d$, well above the observed eight-menu residuals near $10^{-4}$. When the workload is a known mixture of regimes, distances can be averaged using the mixture weights (supplement).

\subsection{Selective prediction beyond the reference library}

The evaluator uses a new agent's test choices to predict its avoidable loss in deployment. On a nonempty suite $S$, let $h_S(\pi,i)=|S|^{-1}\sum_{m\in S}\mathbf 1\{a_\pi(m)\neq a_i(m)\}$ be the fraction of tests on which the new agent and reference $i$ choose differently (normalized Hamming distance). Novelty $q_S(\pi)$ is the smallest of these fractions. Every reference attaining that minimum is a nearest neighbor.
\begin{equation}
 q_S(\pi)=\min_{i\in[L]}h_S(\pi,i),\qquad
 \mathcal N_S(\pi)=\operatorname*{arg\,min}_{i\in[L]}h_S(\pi,i).
 \label{eq:signature-novelty}
\end{equation}
We predict the new agent's mean deployment regret by averaging $\bar r_i$ over all its nearest references. If even the closest reference disagrees too often, the evaluator can withhold the forecast. A separate calibration sample sets this cutoff.

\begin{proposition}[No signature-only open-set certificate]\label{prop:open-set-impossibility}
For any finite benchmark size $B\ge1$ and any possibly randomized predictor whose output depends only on the observed action signature, there exist a decision environment with losses in $[0,1]$, a benchmark $S$ of size $B$, a reference library for which $S$ is $0$-diagnostic, and two deterministic unseen agents with the same signature and novelty zero but mean deployment regrets $0$ and $1$. Any predictor that reports a numerical estimate from this signature has expected absolute error at least $1/2$ on one of the two agents, and this worst-case bound is tight.
\end{proposition}

One sufficient condition for accurate prediction is proximity to a reference in deployment. Suppose a new agent shares a signature with a reference agent and their expected absolute per-menu regret difference in deployment is at most $\kappa$. If the suite is $\epsilon$-diagnostic under regret distance, the new agent's mean regret lies within $\epsilon+\kappa$ of the average for that signature class (supplement). The tests identify the signature class. Verifying proximity requires separate evidence.

\section{Experiments}\label{sec:experiments}

We compare the distinctions each suite preserves within the library, then use the same predictor across suites to assess forecasts for held-out agents.

\subsection{Evaluation Design}\label{subsec:evaluation-design}

\paragraph{Domains, menus, and agents.}
Both domains permit exhaustive enumeration, so the oracle is known for every menu. In subset selection, an agent chooses up to three of five to eight items subject to a capacity constraint. The objective accounts for rewards, risk, pairwise bonuses, and category overlap. In scheduling it can select and order up to four of five to eight jobs with different rewards, processing times, setup families, and deadlines, subject to a time budget. We normalize the utility lost relative to the best feasible action by the range of feasible utilities on that menu, assigning zero regret when the range vanishes. A mean absolute prediction error (MAE) of $0.01$ corresponds to one percentage point of normalized regret. The supplement specifies the generators, objectives, and tie rules.

Every method chooses from the same 500 candidate menus per domain, half baseline (matched) and half shifted. The matched and shifted deployment samples each contain 1{,}000 menus. Each shifted menu shares its underlying case with a baseline menu, but items are riskier in subset selection and deadlines are tighter in scheduling. This lets us change the workload used to value distinctions while holding the available tests fixed.

Each domain has 98 linear-utility, 18 threshold, and six learned reference agents. A separate set of 56 agents calibrates abstention. The represented-family test agents (56 subset, 55 scheduling) are variants of the same linear and threshold rules, generated by multiplying each prototype weight by an independent factor with mean one and standard deviation $0.02$. The outside-family groups (four subset, six scheduling) include one scheduling network of a withheld architecture. Learned agents train on the first 250 candidate menus. Suite selection excludes held-out and external agents.

\begin{figure*}[t]
\centering
\includegraphics[width=\textwidth]{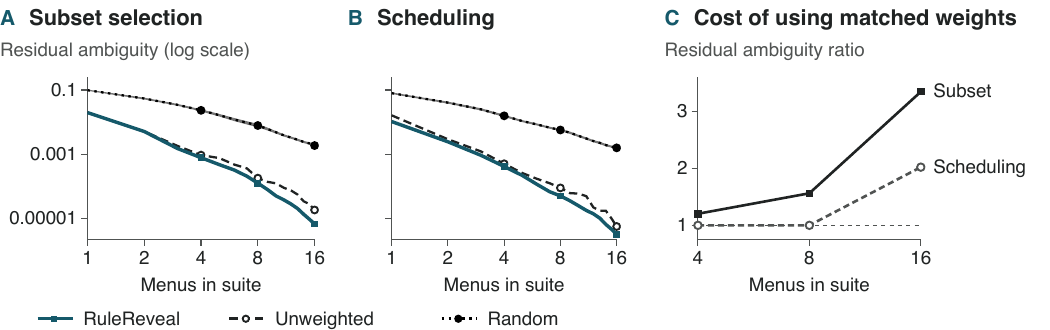}
\caption{Deployment-weighted ambiguity among reference pairs left unresolved as the test budget grows. Panels A and B use the same logarithmic scales and shifted deployment weights. The gray band around the random-suite mean shows $\pm1$ standard error over 100 draws and is difficult to see at this scale. Panel C evaluates two suites on the same shifted workload. The ratio divides residual ambiguity for the matched-weight suite by that for the shifted-weight suite. The line at one marks equal ambiguity.}
\label{fig:efficiency}
\end{figure*}

\paragraph{Selection methods and outcomes.}
We compare prediction with four, eight, and sixteen tests per agent, using eight as the primary budget. The primary design uses action disagreement, $g(d)=d$, and uniform priors $p_i=1/122$. The six same-budget alternatives are unweighted coverage (each pair counts equally), random selection, maximum average regret, $k$-center diversity, facility location, and a coreset that groups menus by reference regret profiles. To compare suites selected for different regimes, we evaluate their residual ambiguity $A(S)$ under a common target workload.

We compare the action-based forecast with the overall library mean and with the same nearest-reference predictor using $L_1$ distance between test regret vectors. To isolate test selection, we hold the action-based predictor, references, and test population fixed. For family exclusion, we remove a family's reference and calibration agents before reselection and recalibration. Random removal provides a size-matched control. If coverage saturates early, we fill the budget in candidate-bank order. At $B=8$, for each domain and regime we use the largest observed novelty cutoff accepting at least ten calibration agents with MAE at most $0.05$.

\subsection{Reference-Library and Held-Out Results}\label{subsec:results}

\paragraph{Changing the target workload.}
Figure~\ref{fig:efficiency} holds the 500 candidate menus fixed and varies the workload used to value agent pairs. In subset selection, the matched and shifted eight-menu suites share three menus (Jaccard overlap $3/13$). When evaluated on the shifted workload, the suite chosen with matched weights leaves $1.56$ times as much ambiguity as the suite chosen with shifted weights. The scheduling suites coincide at budgets four and eight but diverge at sixteen, where the corresponding ratio reaches $2.02$.

Under shifted deployment at eight menus, unweighted selection leaves $1.43$ times as much ambiguity as RuleReveal in subset selection and $1.78$ times as much in scheduling. For the random suites in Figure~\ref{fig:efficiency}, the ratios are $61.7$ and $112.3$. The absolute residuals are small because RuleReveal resolves over $99.9\%$ of the initial pair weight in each setting. At sixteen menus in matched scheduling the comparison reverses, with unweighted selection leaving $0.69$ times RuleReveal's residual. Reselecting tests on 500 bootstrap resamples per deployment bank sometimes changed the menus. With both suites evaluated using full-bank weights, the fifth percentile of the ratio of resampled to original suite value exceeded $0.9997$ in every setting (supplement).

Among reference pairs with identical eight-menu signatures, the largest disagreement rates on 1{,}000 matched deployment menus are $10.1\%$ in subset selection and $6.8\%$ in scheduling. RuleReveal has the smallest observed action-disagreement radius of the seven selectors in all four settings at this budget, using the mean over 100 suites for random selection. For example, under shifted subset selection the radius is $0.090$ for RuleReveal and $0.173$ for unweighted selection.

\paragraph{Predicting held-out regret.}
For held-out variants of the reference rules under matched deployment, the action-based predictor has MAE $0.0025$ for the 56 subset agents and $0.0012$ for the 55 scheduling agents, compared with $0.0999$ and $0.0936$ for the library mean. Only four of the 56 and seven of the 55, respectively, exactly match any reference on all 500 candidate menus. These errors use the same deployment menus to estimate reference means, pair weights, and test-agent targets. Estimating the targets on separate template halves gives mean matched MAEs of $0.0041$ and $0.0036$ across 100 splits.

The next comparison holds the suite fixed and changes the information given to the predictor. Regret vectors on the same eight menus give similar matched-regime MAEs for these agents ($0.0027$ and $0.0011$). When we include all test agents, regret vectors give lower error than action signatures in both domains ($0.0102$ versus $0.0129$ in subset selection and $0.0134$ versus $0.0191$ in scheduling). Proposition~\ref{prop:score-gap} allows a full-range gap. Large deployment-regret gaps were uncommon among pairs with nearly equal scores here. Across the four settings, at most $2.8\%$ of held-out pairs within $0.01$ in mean eight-test regret differ by more than $0.05$ in deployment regret. On the baseline workload, $83\%$ of these nearly score-tied subset pairs and $64\%$ of scheduling pairs nevertheless choose different actions on more than a tenth of the 500 candidate menus. With per-test regret vectors within $0.01$ in mean absolute difference, no pair exceeds the $0.05$ deployment gap in any setting.

\begin{table}[t]
\centering\small
\setlength{\tabcolsep}{4pt}
\begin{tabular}{@{}lrrrr@{}}
\toprule
 & \multicolumn{2}{c}{Subset} & \multicolumn{2}{c}{Scheduling} \\
\cmidrule(lr){2-3}\cmidrule(l){4-5}
Selector & Match. & Shift. & Match. & Shift. \\
\midrule
\multicolumn{5}{@{}l}{\emph{Represented-family test agents (56 / 55)}} \\
RuleReveal & 2.51 & \textbf{2.70} & \textbf{1.17} & \textbf{1.01} \\
Unweighted coverage & 2.64 & 4.45 & 1.34 & 1.37 \\
Score-profile coreset & \textbf{2.35} & 4.82 & 1.91 & 2.47 \\
Maximum average regret & 15.71 & 5.77 & 2.36 & 2.12 \\
$k$-center diversity & 13.82 & 7.04 & 1.33 & 1.26 \\
Facility location & 3.38 & 8.17 & 1.63 & 1.64 \\
Random (mean of 100) & 5.51 & 7.23 & 1.91 & 2.24 \\
\midrule
\multicolumn{5}{@{}l}{\emph{All test agents (60 / 61)}} \\
RuleReveal & 12.91 & 16.55 & 19.15 & 26.12 \\
Unweighted coverage & 11.86 & \textbf{14.67} & \textbf{15.43} & \textbf{19.41} \\
Score-profile coreset & \textbf{11.75} & 15.17 & 19.36 & 26.17 \\
Maximum average regret & 24.91 & 17.83 & 17.45 & 20.95 \\
$k$-center diversity & 20.97 & 18.14 & 18.70 & 23.43 \\
Facility location & 11.85 & 16.36 & 19.83 & 26.86 \\
Random (mean of 100) & 14.69 & 18.55 & 19.24 & 24.74 \\
\bottomrule
\end{tabular}
\caption{Predicting mean deployment regret from eight actions. Entries are mean absolute errors in units of $10^{-3}$. Each selector chooses its own suite for the same predictor, reference agents, targets, and test agents. Bold indicates the lowest error within each column and test population.}
\label{tab:cross-selector}
\end{table}

\begin{figure*}[t]
\centering
\includegraphics[width=\textwidth]{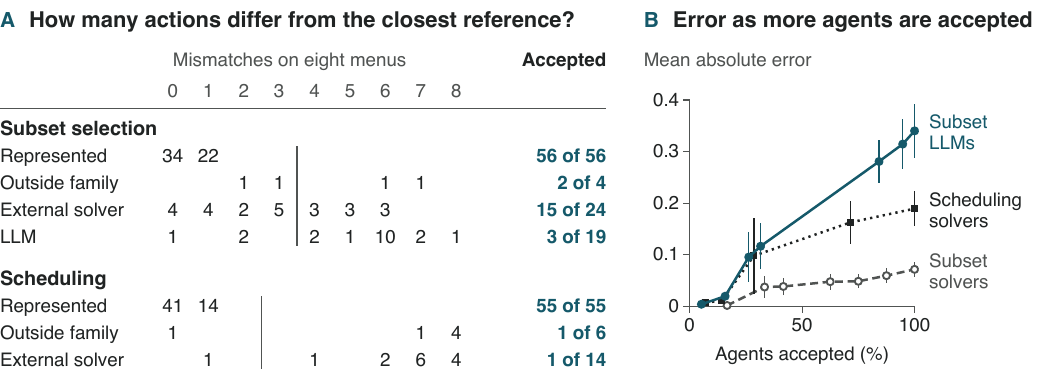}
\caption{Signature mismatches and prediction error on the matched eight-menu suite. In A, entries count agents, blank cells denote zero, and the vertical rule follows the calibrated cutoff (three mismatches in subset selection, two in scheduling). In B, points give coverage and mean absolute error at distinct observed acceptance levels within each population. Whiskers show $\pm1$ standard error across accepted agents when at least two are accepted.}
\label{fig:outoflibrary}
\end{figure*}

\paragraph{Holding the predictor fixed across selectors.}
Table~\ref{tab:cross-selector} compares the seven eight-menu suites using the same action-based predictor. Under both shifted workloads RuleReveal gives the lowest error for represented-family agents. In units of $10^{-3}$ regret, the reductions relative to unweighted selection are $1.75$ in subset selection and $0.36$ in scheduling, with paired $95\%$ bootstrap intervals of $[0.50,3.09]$ and $[0.002,0.707]$. These unadjusted intervals resample individual agents, including variants of the same prototype. The scheduling interval barely excludes zero. Under matched deployment both intervals include zero, and the score-profile coreset gives the lowest subset error.

The shifted gains arise in different ways. In subset selection, using the eight matched-weight menus on the shifted workload gives MAE $0.0044$. Reselecting for shift reduces the error to $0.0027$, compared with $0.0045$ for unweighted selection. Matched and shifted scheduling weights select the same eight menus, so the margin over unweighted selection compares two fixed suites on the shifted workload.

Including outside-family agents favors unweighted selection in all four eight-menu settings under the primary tie rule. At sixteen menus, unweighted selection gives lower error in three of four represented-family comparisons. At eight, RuleReveal gives the highest error on the external scheduling algorithms. Even for familiar scheduling rules, changing only how held-out agents record tied schedules on the tests, with deployment losses fixed, raises matched MAE from $0.0012$ to $0.0088$. For represented families under shift, RuleReveal has the lowest error of the seven selectors in both domains in all 100 overlapping splits that separate construction from evaluation templates (supplement).

\begin{table}[t]
\centering\small
\begin{tabular}{@{}llrrrr@{}}
\toprule
Domain & Family & $n$ & Intact & Random & Removed \\
\midrule
Subset & Threshold & 12 & .0027 & .0022 & .0217 \\
       & Linear    & 44 & .0024 & .0170 & .0683 \\
Scheduling & Threshold & 9  & .0001 & .0001 & .1898 \\
           & Linear    & 46 & .0014 & .0245 & .0550 \\
\bottomrule
\end{tabular}
\caption{What happens when a family is missing from the library? Entries are mean absolute errors on the same $n$ test agents from that family under matched deployment at $B=8$, in regret units. Random removes the same number of references as family removal and averages ten draws. Removed excludes the family before suite selection and calibration.}
\label{tab:family-main}
\end{table}

\paragraph{Withholding a reference family.}
On the matched workload, the median regret distance to the nearest reference for represented-family agents is $0.00045$ in subset selection and $0.00008$ in scheduling. Removing all 18 threshold references raises matched MAE for nine threshold schedulers to $0.1898$, compared with $0.0001$ after random removal of 18 references (Table~\ref{tab:family-main}). Even the reduced library mean gives a smaller error ($0.0608$). In seven of eight linear- or threshold-family comparisons across workloads, at least $90\%$ of the increase persists when we keep the original suite and remove the family only from the prediction library.

Unweighted selection gives lower error in three of the four matched family-removal comparisons. After threshold removal, the predictor abstains on eight of nine threshold schedulers. The five subset-selection threshold agents it accepts have MAE $0.019$. Reducing library size also has a cost. With 32 randomly selected references, median represented-family MAE over 20 subsets rises to $0.011$ in subset selection and $0.015$ in scheduling. The supplement reports all folds.

\paragraph{Calibrating abstention.}
Novelty correlates with absolute prediction error on the matched workload (Spearman $0.39$ in subset selection and $0.33$ in scheduling). Using novelty to identify outside-family agents gives areas under the ROC curve of $1.00$ and $0.90$, based on only four and six such agents. In both domains, all 56 calibration agents meet the mean-error target as a group. The cutoff therefore equals the largest observed calibration novelty, three mismatches for subset selection and two for scheduling, across targets from $0.025$ to $0.10$ and minimum counts of ten or twenty. It accepts 58 of 60 subset agents and 56 of 61 scheduling agents, with respective MAEs of $0.0039$ and $0.0011$.

\subsection{Out-of-Library Stress Test}\label{subsec:out-of-library}

We apply the matched suite and cutoff to 24 external subset algorithms, 14 scheduling algorithms, and language-model agents for subset selection. Of 48 configurations (eight models, six personas each), 30 passed a consistency screen based on stored actions (at most 15\% disagreement on 20 menus answered twice), and 19 completed all 1,000 decisions. In 2,430 of their 19,000 decisions, the reply exceeded capacity or remained unparseable after one retry. The software stored repaired actions. Our primary scoring rule assigns these decisions a common invalid-action code and regret one. Applying this rule to the screen gives 31 passes. The supplement reports results for the other eleven configurations that passed the stored-action screen.

\paragraph{Coverage and prediction error.}
We compare withheld forecasts with observed deployment regret to measure error among abstentions. The predictor accepts 15 of 24 external subset algorithms, with MAE $0.048$ among accepted agents and $0.111$ among abstentions (Figure~\ref{fig:outoflibrary}). It accepts one of 14 scheduling algorithms, with error $0.007$ versus MAE $0.203$ for the others. The three accepted language-model configurations share a base model and have MAE $0.019$. Under the stated rule, the 16 abstentions have MAE $0.400$. Scoring stored repairs gives $0.338$ with the same acceptance decisions.

One language model, prompted to minimize cost, chose the empty subset on all 1,000 decisions. Its test signature matches a reference exactly, so the predictor issues a forecast. That forecast is within $0.004$ of the model's high observed regret ($0.816$). The only two configurations with higher regrets ($0.876$ and $0.868$) both have high novelty.

On the matched eight-menu suite, seven coded responses agreed in 120 of 152 configuration-menu cells ($79\%$), including 13 with seven invalid replies. Novelty varied for six of 19 configurations, but the same three were accepted in every repeat. Calls within each cell were close together in one 29-minute run, limiting evidence about longer-term stability.

\section{Conclusion and Limitations}\label{sec:conclusion}
RuleReveal selects a small set of decision problems to distinguish rules whose actions often differ on the intended workload. In our experiments, eight tests separated reference pairs accounting for over $99.9\%$ of the total disagreement weight on the sampled workloads. Yet two subset-selection rules that agreed on all eight chose differently on 101 of 1,000 baseline cases. The diagnostic radius tells the evaluator how much disagreement the tests can still conceal.

Prediction also depends on which reference agents are available for comparison. In seven of eight comparisons across the linear and threshold families, removing a family from the prediction library while keeping the tests fixed reproduced at least $90\%$ of the error increase observed when we excluded the family before selecting the tests. Our construction shows that two unseen agents can match the same reference on every test while one makes the best feasible choice in deployment and the other makes the worst.

Our small tasks let us measure each choice against a known optimum, and controlled shifts let us sample the changed workload before selecting tests. An unexpected shift could make disagreements that the suite misses more frequent. When agents vary their choices, repeated tests can show whether an observed disagreement persists.

When two familiar rules agree on every test but often choose differently in use, a case that separates them fills a gap in the benchmark. When a future agent matches a reference, the evaluator still needs evidence that their losses are similar on the intended workload. Reporting the largest unresolved disagreement among reference rules alongside the predictor's error on held-out agents from the intended population shows what the tests distinguish and for whom their results have proved predictive.

\bibliography{aaai2027}

\clearpage
\appendix
\section*{Technical Supplement} This supplement accompanies the paper accepted at the 41st AAAI Conference on Artificial Intelligence (AAAI-27).
The experimental design begins on p.~\pageref{app:experimental-details}, the external-agent protocols on p.~\pageref{app:external-agents}, and the proofs on p.~\pageref{app:proofs}. The worked example, selector and family comparisons, and response-stability checks begin on p.~\pageref{app:additional}.

\section{Additional Theoretical Results}\label{app:theory-results}

\begin{lemma}[Ordering of deployment distances]\label{lem:distance-ordering}
Let $D^{\mathrm{act}}_{ij}$ and $D^{\mathrm{reg}}_{ij}$ denote the deployment distances induced by action disagreement and regret distance. Then $D^{\mathrm{reg}}_{ij}\le D^{\mathrm{act}}_{ij}$ for every $i,j$. Consequently, every benchmark that is $\epsilon$-diagnostic under action disagreement is also $\epsilon$-diagnostic under regret distance.
\end{lemma}

Call a deterministic selection rule \emph{score-measurable} if its selected menu indices are a deterministic function only of the per-menu regret matrix $(r_i(m))_{i\in[L],m\in\mathcal M_{\mathrm{test}}}$, not menu contents or action responses.
\begin{proposition}[Limits of score-measurable selection]\label{prop:score-measurable}
For every $M\ge2$, there exist a reference library, a candidate bank of $M$ menus, a unit menu budget, and a deployment distribution with strictly positive graded pair weights $w_{ij}=p_ip_jD_{ij}$ such that every deterministic score-measurable rule leaves residual ambiguity $A(S)=A(\varnothing)$ on at least $M-1$ of the $M$ possible relabelings of the candidate bank, while greedy selection on $F$ attains $A(S)=0$ on every relabeling.
\end{proposition}

\begin{corollary}[Diagnostic certificate]\label{cor:diagnostic-certificate}
Let $w_{ij}=p_ip_j\mathbf 1\{D_{ij}>\epsilon\}$. A selected set $S$ is $\epsilon$-diagnostic if and only if $F(S)$ equals the total positive pair weight. Each uncovered positive-weight pair certifies a remaining deployment ambiguity.
\end{corollary}

\begin{corollary}[Minimum diagnostic suite]\label{cor:test-cover}
Let $\mathcal P_\epsilon=\{(i,j):D_{ij}>\epsilon\}$ and $Q=|\mathcal P_\epsilon|\ge1$. If an $\epsilon$-diagnostic suite exists, greedy selection by the number of newly separated pairs in $\mathcal P_\epsilon$ returns a suite of size at most $(1+\ln Q)\operatorname{OPT}_\epsilon\le(1+2\ln L)\operatorname{OPT}_\epsilon$. In the binary-action all-pairs special case, the problem is exactly minimum test collection; no polynomial-time algorithm attains an $o(\log L)$ approximation unless $\mathrm P=\mathrm{NP}$.
\end{corollary}
An $\epsilon$-diagnostic suite exists only if the candidate bank separates every pair in $\mathcal P_\epsilon$.

\paragraph{Interpreting residual ambiguity in regret units.}
Let $I,J$ be independent draws from the reference prior $p$ and let $E_S$ denote the event that they have the same signature on $S$. With $g(d)=d$, symmetry of either deployment distance and $D_{ii}=0$ give
\[
\mathbb E[D_{IJ}\mathbf 1_{E_S}]
=2\sum_{i<j}p_i p_j D_{ij}\mathbf 1\{\sigma_S(i)=\sigma_S(j)\}=2A(S).
\]
Because $|\bar r_i-\bar r_j|\le D_{ij}$ for each pair, $2A(S)$ also bounds the expected gap in mean deployment regret left unresolved, counting separated pairs as zero. An expectation conditional on a matching signature would instead have upper bound $2A(S)/\Pr(E_S)$. On the empirical matched deployment banks, the unconditional upper bounds at eight menus are below $0.000286$ for subset selection and $0.000102$ for scheduling under uniform reference weights and action distance.

\paragraph{Estimation from sampled deployment menus.}
Given i.i.d. deployment menus $m_1,\ldots,m_n\sim\nu$, define $\widehat D_{ij}=n^{-1}\sum_{t=1}^n\rho_{m_t}(i,j)$.
\begin{proposition}[Uniform estimation of deployment distance]\label{prop:distance-concentration}
For any $\delta\in(0,1)$, with probability at least $1-\delta$,
\begin{equation}
\max_{i<j}|\widehat D_{ij}-D_{ij}|\le \eta_n(\delta):=\sqrt{\frac{\log(2\binom{L}{2}/\delta)}{2n}}.
\label{eq:uniform-distance-bound}
\end{equation}
\end{proposition}
\begin{corollary}[Robustness to estimated deployment weights]\label{cor:empirical-robustness}
Suppose $g$ is $K_g$-Lipschitz. Use population weights $w_{ij}=p_ip_jg(D_{ij})$ and empirical weights $\widehat w_{ij}=p_ip_jg(\widehat D_{ij})$. Let $F$ and $\widehat F$ denote the corresponding objectives, let $S^\star$ maximize $F$ under $|S|\le B$, and let $\widehat S_G$ be greedy for $\widehat F$. On the event in Proposition~\ref{prop:distance-concentration},
\begin{equation}
F(\widehat S_G)\ge(1-1/e)F(S^\star)-\frac{2-1/e}{2}K_g\eta_n(\delta).
\label{eq:empirical-greedy-guarantee}
\end{equation}
\end{corollary}
For graded weights $g(d)=d$, $K_g=1$. Threshold weights are not Lipschitz, but empirical and population classifications coincide on the same event whenever every $D_{ij}$ lies more than $\eta_n(\delta)$ from the threshold.

\begin{proposition}[Sufficient out-of-library proximity]\label{prop:external-proximity}
Suppose $S$ is $\epsilon$-diagnostic under regret distance. Let a new agent $\pi$ share its signature with a reference agent $i$, and suppose $D(\pi,i):=\mathbb E_{m\sim\nu}|r_\pi(m)-r_i(m)|\le\kappa$. Then the mean deployment regret of $\pi$ differs by at most $\epsilon+\kappa$ from the mean deployment regret of every reference agent sharing that signature, and hence from their average.
\end{proposition}

\section{RuleReveal Implementation}\label{app:implementation}
\begin{algorithm}[H]
\caption{RuleReveal}\label{alg:rulereveal}
\begin{algorithmic}[1]
\REQUIRE Agent actions $a_i(m)$, pair weights $w_{ij}$, menu budget $B$
\STATE $S\leftarrow\varnothing$; mark every pair $(i,j)$ uncovered
\FOR{$t=1,\ldots,B$}
  \STATE Choose $m_t$ maximizing the weight of uncovered pairs with $a_i(m_t)\neq a_j(m_t)$
  \IF{the maximum marginal gain is zero}
    \STATE \textbf{break}
  \ENDIF
  \STATE $S\leftarrow S\cup\{m_t\}$; mark all pairs separated by $m_t$ covered
\ENDFOR
\RETURN $S$ and the uncovered pair set
\end{algorithmic}
\end{algorithm}

A direct implementation costs $O(B|\mathcal M_{\mathrm{test}}|L^2)$. Bitset representations and lazy marginal evaluation can reduce practical cost without changing the objective.

\section{Exact Optimization and Computational Verification}\label{app:optimization-checks}
For small candidate pools, the exact benchmark follows from the integer program (solved by branch and bound)
\begin{align}
\max_{x,y}\quad &\sum_{i<j}w_{ij}y_{ij} \label{eq:exact-ip}\\
\text{s.t.}\quad &y_{ij}\le \sum_{m\in\mathcal M_{\mathrm{test}}}c_{ijm}x_m &&\forall i<j,\nonumber\\
&\sum_{m\in\mathcal M_{\mathrm{test}}}x_m\le B,\qquad x_m,y_{ij}\in\{0,1\},\nonumber
\end{align}
where $c_{ijm}=\mathbf 1\{a_i(m)\neq a_j(m)\}$. On small instances, we use the integer program to measure the gap between greedy and optimal selection.

\begin{table}[!htpb]
\centering\footnotesize
\setlength{\tabcolsep}{10pt}
\caption{Greedy against exact selection on tiny instances. Each row averages 50 random instances; G/E is the ratio of the greedy objective to the exact optimum.}
\label{tab:exact-greedy}
\begin{tabular}{lr}
\toprule
Instance $L\times M$, $B$ & Mean G/E \\
\midrule
$4\times6$, 2  & 1.000 \\
$6\times8$, 3  & 0.993 \\
$8\times10$, 3 & 0.993 \\
$10\times12$, 4 & 0.993 \\
\bottomrule
\end{tabular}
\par\vspace{2pt}
{\footnotesize\itshape Note. Exhaustive search and branch-and-bound agree on the optimal objective in all 200 instances. Greedy attains the exact optimum in 173 of 200 instances; its minimum objective ratio over all instances is 0.929.}
\end{table}

\paragraph{Optimization and theorem checks.}
Exact selection is computed by exhaustive search and by branch-and-bound solution of~\eqref{eq:exact-ip}; the two agree on the optimal objective in all 200 tiny instances of Table~\ref{tab:exact-greedy}, allowing different selected sets only when the optimum is tied. Greedy attains the exact optimum in 173 instances, has a mean objective ratio of at least $0.993$ in every instance class, and has a minimum ratio of $0.929$ after rounding. The smallest observed ratio exceeds the theoretical lower bound of $1-1/e$. Separate computational checks reconstruct the score-equivalence example, the pairwise characterization, the coverage reductions, the finite-sample calculations, and the open-set construction. These checks test the implementation against the theoretical results.

\section{Additional Experimental Design Details}\label{app:experimental-details}
\begingroup
\paragraph{Resource-constrained subset selection.}
A menu contains five to eight items with reward, cost, risk, and category attributes. An action selects at most three items subject to a capacity between 8 and 15. For feasible subset $S$, the oracle utility is
\[
U(S)=R(S)+C(S)-36Q(S)-2O(S),
\]
where $R(S)$ is total reward, $C(S)$ is the complementarity bonus, $Q(S)$ is total risk, and $O(S)$ counts items beyond the first in each selected category. Item cost enters through the capacity constraint. Controlled agents include linear scorers, policies omitting selected objective components, and threshold rules. Item risk lies in $[0.05,0.40]$ under matched deployment and $[0.20,0.60]$ under shifted deployment.

\paragraph{Batching and scheduling.}
A scheduling menu offers five to eight jobs. A feasible sequence $a$ contains at most four and must fit within a time budget of 8 to 15, including setup time when consecutive jobs change family. Let $C_j(a)$ be job $j$'s completion time, $d_j$ its deadline, $v_j$ its reward, $h_j$ its lateness penalty, and $K(a)$ the number of family switches. With switch penalty $c$ and completion-time coefficient $b$, the oracle maximizes
\[
 U(a)=\sum_{j\in a}\big[v_j-h_j(C_j(a)-d_j)_+-bC_j(a)\big]-cK(a).
\]
The first job incurs no switch. The empty schedule is feasible. The controlled reference rules vary objective weights, omitted components, and deadline thresholds. Deadlines lie in $[4,15]$ under matched deployment and $[2,9]$ under shifted deployment.

\paragraph{Candidate and deployment banks.}
Each domain uses a fixed bank of 500 candidate menus, half drawn from the matched configuration and half from the shifted, or stress, configuration. The candidate bank remains unchanged across all benchmark-selection comparisons. Matched and shifted deployment banks contain 1{,}000 menus each and are paired by latent template, so each pair differs only in item risk for subset selection or deadline for scheduling.
\endgroup

\begingroup
In each domain, six learned references score each feasible action with a neural network fitted to its four aggregate features and oracle utility. All six networks have one hidden layer of width 16. Two use all training examples, two use a 15\% subsample, and two use noisy utility labels, with two fits per training condition. The held-out learned networks have width four. The controlled test policies from represented families retain the reference prototype's threshold where applicable and multiply each component weight by an independent factor $1+0.02Z$, with $Z$ standard normal. For the primary action scores, the implementation takes the first maximum in floating-point arithmetic. Feasible actions are enumerated by increasing length and then by item or job order within a length. The predictor separately averages all references tied at the minimum signature distance.

The held-out population is divided before evaluation into calibration and test splits. Each domain contains 56 calibration agents. The subset-selection test split contains 60 agents, including 56 from families represented in the reference library and four from outside families. The scheduling test split contains 61 agents, with 55 represented-family and six outside-family agents. The calibration split contains two outside-family subset agents and one outside-family scheduling agent.

This separation prevents test outcomes from influencing benchmark construction or abstention calibration. Learned policies are fitted on the first 250 menus of each domain's candidate bank. Four of the eight menus selected for matched subset selection are among the training menus for the six learned references. No menus from either the matched or shifted deployment bank are used to fit any policy. The full 500-menu candidate bank also distinguishes most held-out agents from every reference policy. Among represented-family test agents, only 4 of 56 subset-selection agents and 7 of 55 scheduling agents exactly match a reference agent on all 500 candidate menus; none of the four subset or six scheduling outside-family test agents does so. Within the reference libraries, 15 of 122 subset agents and 21 of 122 scheduling agents share a full candidate-bank action vector with another reference agent.
\endgroup

\begingroup
Let $\mathcal C_{d,r}$ denote the calibration agents for domain $d$ and regime $r$, and let
\[
\mathcal T_{d,r}=\{q_S(\pi):\pi\in\mathcal C_{d,r}\}
\]
be the distinct novelty values observed in that split. We select
\begin{equation}
\begin{aligned}
\tau^\star_{d,r}
=\max\{\tau\in\mathcal T_{d,r}:\;&
N_{\mathrm{cal},d,r}(\tau)\ge10,\\
&\operatorname{MAE}_{\mathrm{cal},d,r}(\tau)\le0.05\},
\end{aligned}
\label{eq:abstention-threshold}
\end{equation}
where $N_{\mathrm{cal},d,r}(\tau)$ counts calibration agents with $q_S(\pi)\le\tau$. If no cutoff qualifies, the procedure abstains on every agent in that setting. Otherwise, the largest qualifying cutoff is used, and a new agent is accepted when $q_S(\pi)\le\tau^\star_{d,r}$. The threshold is fixed before any test-agent outcome is examined. We report the primary MAE target of $0.05$ and sensitivity to $0.025$ and $0.10$. Under matched deployment the error constraint is slack. At the largest observed calibration novelty every one of the 56 calibration agents is accepted, with calibration error $0.0070$ in subset selection and $0.0011$ in scheduling, so error targets $0.025$, $0.05$, and $0.10$ combined with minimum counts of ten or twenty all return the same cutoffs, $0.375$ and $0.25$. Under shifted deployment both domain cutoffs are $0.25$. The abstention rates of the matched external populations are therefore set by where each population's novelty falls relative to the largest calibration novelty, not by the error target.
\endgroup

\begingroup
We trace residual deployment-weighted ambiguity over menu budgets and compare methods under identical candidate banks. Because the candidate bank is fixed, differences between matched-regime and shifted-regime selection reflect deployment weighting rather than access to different tests.

For held-out and external agents, the primary prediction outcome is absolute error in mean deployment regret. We compare action signatures with score vectors and the library mean, and relate signature novelty to prediction error. Selective prediction is summarized by accepted-sample error and risk-coverage curves. Small outside-family and external subgroups are interpreted descriptively.

We complement Proposition~\ref{prop:distance-concentration} by resampling deployment menus, recomputing pairwise distances and the $B=8$ benchmark, and evaluating each resampled selection under the original full-bank weights. This separates stability of diagnostic value from stability of the exact selected menus.
\endgroup
\paragraph{Menu-bank validation.}
All feasible actions are enumerated, and oracle and agent ties follow fixed deterministic rules. Generation checks require nontrivial feasible sets, objective variation, diversity in oracle action size, and a material but nonuniversal response to the paired shift. The final banks pass all 65 checks. The shift changes the oracle action in 55.4\% of paired subset menus and 74.4\% of paired scheduling menus, and changes oracle action size in 53.7\% and 36.4\%, respectively. Empty oracle actions account for at most 4.3\% of any bank.

\paragraph{Held-out agent construction.}
Subset selection has 116 held-out agents, 110 from represented families and six from outside families; scheduling has 117, again 110 represented and seven outside. The calibration and test splits are assigned before analysis. We classify a held-out agent as represented-family when its architecture and training mechanism are present in the reference library, and as outside-family when at least one defining element is absent. The label follows this definition rather than the construction route, so an agent produced by withholding an architecture counts as outside-family even when it is generated alongside withheld-seed agents. We record experimental split, family, architecture, and represented-family status separately. The subset outside-family agents include both near-boundary and clearly departing behavior; the scheduling outside-family agents are farther from the library on the selected signatures.

\paragraph{Baseline definitions.}
We compare RuleReveal with six alternatives. \emph{Random selection} samples menus without using agent responses. \emph{Maximum average regret} prioritizes menus on which the reference library performs poorly on average, but does not account for whether selected menus separate the same pairs repeatedly. \emph{Unweighted coverage} uses the same pair-coverage structure as RuleReveal but removes deployment consequence from the pair weights. \emph{$k$-center diversity} spreads selected menus across a fixed normalized menu-feature representation. \emph{Facility location} selects a coreset that represents the candidate bank in that same feature space. The \emph{score-profile coreset}, a score-based selector, represents each candidate menu by its vector of reference-agent regrets and greedily selects the menus that minimize the summed Euclidean distance from every candidate menu to its nearest selected menu, a $k$-medoid construction. It uses no action information, and it is neither an item-response-theory fit nor a transferability-based reduction. Each method receives the identical candidate bank and menu budget. For small candidate pools, the integer program in~\eqref{eq:exact-ip} supplies the exact deployment-weighted optimum.

\paragraph{Evaluation measures and resampling.}
For the reference library, the primary outcome is residual deployment-weighted ambiguity $A(S)$ in~\eqref{eq:residual-ambiguity}. Complementary diagnostics include the fraction of consequential pair weight covered, the diagnostic radius $\epsilon(S)$, and selected-menu redundancy. To measure sensitivity to deployment misspecification, we select from the common candidate bank under matched and shifted weights, compare the resulting suites and their standard-versus-stress composition, and evaluate both under the same target deployment weights. To measure optimization quality, we compare greedy and exact objective values on instances for which exact solution is feasible.

Deployment distances are estimated from 1{,}000 deployment menus per regime. Proposition~\ref{prop:distance-concentration} treats the deployment menu as the sampling unit and the reference library as a fixed finite population. We can therefore examine menu-level variation in $\widehat D_{ij}$, achieved objective value, suite overlap, and menu-selection frequency, but such an analysis would quantify uncertainty in the deployment weights rather than population uncertainty over agent architectures. We do not interpret the reference library as an i.i.d. sample from the space of possible agents.

\section{Secondary Results}\label{app:secondary}
\begingroup
\paragraph{Deployment weighting across budgets and distance specifications.}
Figure~\ref{fig:efficiency} compares matched-regime and shifted-regime selection while holding the 500-menu candidate bank fixed. In subset selection, the action-distance suites have Jaccard overlap 0.33 at budget four and 0.23 at budget eight. The shifted-weight suite contains four stress menus at budget four and seven at budget eight, compared with three and four under matched weights. Evaluated under shifted deployment, selecting with matched rather than shifted weights leaves 1.20, 1.56, and 3.34 times as much residual ambiguity at budgets four, eight, and sixteen.

Scheduling provides a boundary case. Under action distance, matched- and shifted-regime suites coincide through budget eight, so deployment weighting does not change the selected benchmark at the primary budget. They diverge at budget sixteen, where the wrong-regime penalty reaches 2.02. Under regret distance, the shifted-target penalty ranges from 1.34 to 2.22 in subset selection and from 1.45 to 2.42 in scheduling. Deployment weighting matters when the target distribution changes which unresolved distinctions are valuable; it need not alter the selected suite when the same menus separate the high-value pairs under both regimes. Table~\ref{tab:wrong-regime} adds the reverse direction, in which the regret-distance penalty falls below one in two scheduling cells.
\endgroup

\begingroup
\paragraph{Compact signatures are not full-policy identities.}
At $B=8$, the matched/action benchmark has diagnostic radius 0.101 in subset selection and 0.068 in scheduling. Only 4 of 56 represented-family subset test agents and 7 of 55 represented-family scheduling test agents exactly reproduce any reference policy over the full 500-menu candidate bank. Thus the predictive result does not rely on literal policy duplication.

\paragraph{Prediction becomes less reliable when held-out behavior is farther from the library.}
Represented-family test agents have median novelty zero in both domains and prediction error below 0.003. Outside-family agents have median novelty 4.5 mismatches in subset selection and eight mismatches in scheduling, with overall prediction MAE 0.159 and 0.184.

Among the four outside-family subset agents, the two accepted agents have mean error 0.042, compared with 0.275 for the two abstained agents. In scheduling, the sole accepted outside-family agent has error zero, while the five abstained agents average 0.221. These small groups do not support population inference, but they illustrate the intended interpretation of novelty as empirical library support.
\endgroup

\begingroup
\begin{table}[!htpb]
\centering\small
\setlength{\tabcolsep}{3pt}
\renewcommand{\arraystretch}{1.05}
\caption{Signature novelty and selective prediction at budget $B=8$ under matched deployment. Novelty is the median nearest-signature mismatch out of eight selected menus. Abst. is the share above the calibrated domain-specific threshold. Accepted and abstained subgroups are small and are interpreted descriptively. Language-model errors use the stated invalid-action rule. Table~\ref{tab:llm-strict} gives the corresponding values under the software repairs.}
\label{tab:case}
\begin{tabular}{@{}ll rc c cc@{}}
\toprule
& & & & & \multicolumn{2}{c}{MAE} \\
\cmidrule(l){6-7}
Domain & Population & $n$ & Nov. & Abst. & Acc. & Abst. \\
\midrule
\multirow{3}{*}{Subset}
     & Outside family  & 4  & 4.5 & 50\% & 0.042 & 0.275 \\
     & External algs.  & 24 & 3.0 & 38\% & 0.048 & 0.111 \\
     & Language models & 19 & 6.0 & 84\% & 0.019 & 0.400 \\
\midrule
\multirow{2}{*}{Scheduling}
     & Outside family  & 6  & 8.0 & 83\% & 0.000 & 0.221 \\
     & External algs.  & 14 & 7.0 & 93\% & 0.007 & 0.203 \\
\bottomrule
\end{tabular}
\end{table}

\begin{table}[t]
\centering\small
\begin{tabular}{@{}lrr@{}}
\toprule
Test population & Subset & Scheduling \\
\midrule
Represented family & $0.39\pm0.07$ & $0.25\pm0.06$ \\
Outside family & $4.50\pm1.19$ & $6.50\pm1.31$ \\
External algorithm & $2.83\pm0.42$ & $6.50\pm0.51$ \\
Language model & $5.21\pm0.46$ & -- \\
\bottomrule
\end{tabular}
\caption{Mean mismatches out of eight menus against the nearest reference on the matched suite ($\pm1$ standard error across agents in each group). Figure~\ref{fig:outoflibrary} gives the counts at every mismatch level. Language models were evaluated only on subset selection.}
\label{tab:novelty-means}
\end{table}

\paragraph{Accepted and abstained external agents.}
Table~\ref{tab:novelty-means} summarizes the mismatch counts in Figure~\ref{fig:outoflibrary} for each population.

Among the 24 external subset algorithms, the 15 accepted algorithms have MAE 0.048, compared with 0.111 for the nine abstained algorithms. In scheduling, the sole accepted external algorithm has error 0.007, while the 13 abstained algorithms average 0.203. Among the 19 analyzed language-model agents, the three accepted configurations have MAE 0.019, compared with 0.400 for the 16 abstained configurations.
\endgroup

\begingroup
\paragraph{Bootstrap stability of diagnostic value.}
With 122 reference agents there are 7{,}381 unordered pairs. For 1{,}000 deployment menus and $\delta=0.05$, Proposition~\ref{prop:distance-concentration} gives a simultaneous pair-distance bound that rounds to $0.079$. We complement this worst-case bound with 500 bootstrap resamples of each deployment bank. Under the primary action-distance specification, the 95th percentile of the maximum pair-distance deviation ranges from 0.055 to 0.059 across the four domain-regime combinations; across all 4{,}000 bootstrap resamples and both distance specifications, the largest observed deviation is 0.075, below the simultaneous bound. The fifth percentile of the full-bank diagnostic-value ratio never falls below 0.999785. The ratio is $F(S_{\mathrm{boot}})/F(S_{\mathrm{full}})$, where $S_{\mathrm{boot}}$ is the suite selected from the resampled deployment weights, $S_{\mathrm{full}}$ is the suite selected from the full deployment bank, and $F$ is evaluated under the full-bank weights in both the numerator and the denominator. It measures the stability of the achieved design value and is not an independent validation on new deployment menus. Exact menu identity is much less stable: median Jaccard overlap is 0.333 and 0.778 for matched and shifted subset selection, while both scheduling regimes have median overlap one; exact-suite reproduction ranges from 4.4\% to 95.4\%. These results match the distinction in Corollary~\ref{cor:empirical-robustness}: near-substitute menus can exchange rank under estimated weights while preserving almost all diagnostic value.
\endgroup

\begingroup
\paragraph{Scale of the evaluation.}
Across both domains, the primary evaluation contains 534 agent-domain instances: 244 reference agents, 233 synthetic held-out agents, and 57 external optimization-algorithm or language-model agents.
\endgroup

\section{External-Agent Construction and Detailed Results}\label{app:external-agents}
\begingroup
\paragraph{Language-model responses expose the deterministic-agent boundary.}
A separate seven-repeat pass on fifteen analyzed configurations measures response stability on a distinct eight-menu suite. Across 120 agent-menu cells, 74\% return the same action on all seven repetitions, every cell has a strict modal action, 92\% have modal share at least five of seven, and mean modal share is 0.93. The repeated suite differs from the matched/action suite used in the case study, so these observations characterize stochasticity rather than providing a consensus-signature robustness check for the case-study results. The supplement's final section reports repeated measurements on the case-study suite itself.
\endgroup
\paragraph{External optimization algorithms.}
The first external population contains 24 subset-selection and 14 scheduling optimizers drawn from seven and six mechanism families respectively, none of which contributes an action or a pair weight to benchmark construction. The subset-selection agents include greedy rules based on reward or reward-to-cost ratio, risk-penalized greedy rules at five penalty levels, knapsack dynamic programs at two discretizations, dynamic programs with a misweighted risk term, depth-first search with node budgets of one, two, three, or six, and threshold satisficers. The scheduling agents include shortest processing time, earliest due date, weighted shortest processing time, apparent tardiness cost at five lookahead values, setup-family batching, and depth-first search with node budgets from five to 800. Each algorithm is deterministic with a fixed tie rule, and every action uses the same canonical enumeration and empty-action sentinel as the reference agents. Evaluating all 38 algorithms on the complete candidate and deployment banks of their domains yields 95{,}000 agent-menu evaluations: 500 candidate menus and 2{,}000 paired deployment menus for each algorithm.

\paragraph{Language-model agents.}
We screen eight language models from three providers. These are three OpenAI models, \texttt{gpt-4o}, \texttt{gpt-4o-mini}, and \texttt{gpt-4.1}, at their August 2024, July 2024, and April 2025 releases; three Anthropic models, \texttt{claude-sonnet-4-5}, \texttt{claude-haiku-4-5}, and \texttt{claude-opus-4-5}; and two xAI models, the reasoning and non-reasoning releases of \texttt{grok-4.20}. A third xAI release was screened out before collection because its endpoint does not accept the single-turn chat requests the protocol issues. Each model is crossed with six personas, and we call each model-plus-persona combination a model-prompt agent. The personas fall into two kinds: the reward maximizer, risk-averse selector, cost minimizer, and satisficer change the agent's objective, while the step-by-step deliberator and terse answerer change its reasoning or response protocol rather than its objective. The screening pool therefore contains 48 model-prompt configurations, the eight models crossed with the six personas. Table~\ref{tab:llm-identifiers} lists the dated provider identifiers. Language-model agents are evaluated only in the subset-selection domain.

The repeat pass records the complete response for every call, so its cost is measured rather than estimated. Seven repeats of eight menus for fifteen agents yield 840 recorded decisions, but 117 of those required the single format-only retry, producing 957 API calls in total. Together they consumed 482{,}149 tokens, 319{,}099 of them prompt tokens, at a median latency of 1.5 seconds for xAI agents and 2.7 seconds for OpenAI agents. Ninety-seven replies remained unparseable after the retry and count as invalid actions. Counting only each decision's final attempt would omit 117 calls and 88{,}983 tokens. Per-call latency and token measures are available for the repeat pass; provider billing gives total usage for this phase of the study.

Across screening, collection, and the repeat pass, the primary study uses 45.5 million tokens at a total provider charge of \$327. Anthropic accounts for 29.1 million tokens and \$266, OpenAI for 6.9 million and \$44, and xAI for 9.6 million and \$17. Unit price differs by a factor of 5.1 between the most and least expensive provider, while token volume also reflects agent behavior: protocol-heavy personas often exhaust the fixed response budget even when they return no usable action. These totals include calls for configurations outside the analyzed sample, which prevents a direct comparison of per-agent costs across providers. The follow-up collection recorded another $16{,}496$ decisions across the repeat tests, the eleven completed configurations, and the higher-token runs. Together these used $17.8$ million tokens, including retries.

The prompt gives item identifiers, rewards, costs, risks, categories, capacity, and the maximum number of items. The oracle also uses pairwise bonuses and numerical utility weights that the prompt omits. The stress test evaluates the policies induced by these prompts. A valid reply ends with the selected item identifiers. The empty subset is feasible. The oracle chooses it on 43 of the 1,000 shifted deployment menus (4.3\%). Calls use minimal randomness where supported, but the analysis does not assume identical responses to repeated prompts. An infeasible selection, or a reply that remains unparseable after one format reminder, is retained as an invalid action and receives regret one on the normalized scale. Parse failures, format retries, infeasible selections, and fallback encodings are recorded separately, distinguishing response-process failures from feasible but suboptimal decisions. The collection software stored repaired actions for both types of failure: an unparseable reply was stored as a fallback selection, and a selection that exceeded capacity was stored after items were dropped until it became feasible. Among the $19{,}000$ decisions of the 19 analyzed configurations, $1{,}728$ were fallback selections and $702$ were capacity repairs. For the primary estimates, we assign all $2{,}430$ decisions regret one and a common invalid-action code. No reference action has this code. Table~\ref{tab:llm-strict} lists the effect on every configuration.

The screening pool contains eight base models and 48 model-prompt configurations. Each configuration answers the same 20-menu sample twice; configurations with disagreement above 15\% are excluded. All 48 complete the screen. Under the invalid-action coding, 31 pass the consistency rule. Two invalid replies count as agreement, so passing measures repeatability of the coded response, including repeated failures. The screen used during collection compared repaired actions and admitted 30 configurations. The additional configuration that passes under invalid-action coding, the non-reasoning \texttt{grok-4.20} reward maximizer, completed screening only. Of the 30 admitted configurations, 19 completed all $1{,}000$ decisions during the primary evaluation. Each passing agent is assigned the 500-menu candidate bank and 250 paired deployment templates under both regimes, for 1{,}000 evaluations per agent. Because responses are collected on the complete candidate bank before suite selection, the eight-menu signature uses previously observed actions rather than a new set of post-selection calls. The 19-agent analyzed sample contains eight OpenAI, four Anthropic, and seven xAI configurations, spanning all eight models and all six personas and contributing 19{,}000 agent-menu evaluations. The other eleven completed the evaluation in a follow-up collection. We report their results separately in the supplement's final section.

A separate repeat pass collects seven fresh responses on each of eight candidate menus for the fifteen analyzed agents available from their providers at that stage, yielding 840 recorded decisions from 957 API calls after format-only retries. Seven responses permit estimation of a modal action rather than imposing an exact-identity criterion. The four remaining Anthropic agents have three observations on each screening menu because those menus are answered twice during screening and again in the full candidate-bank evaluation. Three of the four reproduce the same action on all twenty menus across the three observations and the fourth does so on nineteen, a mean stability of 0.99 compared with 0.81 for the other agents. Their case-study quantities use the same primary-response definition as those of every other agent. Complete candidate-bank responses also provide diagnostic signatures for seven additional Anthropic configurations without a shifted-regime target; three have a complete matched-regime target.

The four analyzed Anthropic agents use the terse or satisficer personas, so their novelty could reflect persona composition rather than model family. The seven additional signatures (two reward-maximizer, two risk-averse, two satisficer, and one step-by-step configuration) lie between five and eight mismatches, compared with four to six among the analyzed Anthropic agents. The three with matched-regime targets have mean deployment regret 0.975, compared with 0.44 for the 19 analyzed agents, and sit at novelty seven, eight, and eight, above the three-mismatch operating point. Their nearest-signature error is 0.91, compared with 0.90 for the library-mean baseline. These configurations often exhaust the response budget and return invalid actions, placing them far from every reference signature and pushing regret toward the invalid-action penalty. No language-model response enters benchmark selection, deployment-distance estimation, or abstention calibration. The agent is the unit of analysis; calls and token use measure computational expenditure rather than statistical sample size.

\paragraph{Decision stability.}
Test-retest disagreement varies substantially across model-prompt agents even under minimal-randomness configurations. Across the eight models, self-disagreement on the repeated screen ranges from 0\% to 20\% for the terse answerer, 0\% to 40\% for the satisficer, 0\% to 60\% for the cost minimizer, 0\% to 40\% for the risk-averse selector, and 0\% to 35\% for the step-by-step deliberator and the reward maximizer. No persona is stable on every model under the invalid-action coding: the terse answerer passes the screen on seven of eight models, the satisficer on six, the step-by-step deliberator and the reward maximizer on five each, and the cost minimizer and the risk-averse selector on four each. Stability is therefore an empirical property of the model-prompt agent, not a property that follows from the persona instructions alone. Screening excludes configurations with high observed disagreement but does not establish deterministic behavior on the selected benchmark.

\paragraph{Signature stability on the diagnostic menus.}
The repeat pass shows that model-prompt agents are not deterministic. Across the 120 agent-menu cells, 74\% return an identical action on all seven repeats, so a literal identity criterion would retain only 4 of the 15 agents; as elsewhere in this paper, a reply that remains unparseable after the single format-only retry counts as an explicit invalid action for this comparison. Each cell has a majority action. In 92\% of cells, that action occurs in at least five of the seven responses. The mean modal share is 0.93. Novelty on the repeated suite varies across the seven repeats for 4 of the 15 agents.

Instability is concentrated where the response-process results predict: 38\% of cells vary for OpenAI agents against 13\% for xAI, and by persona the rate falls from 50\% for the step-by-step deliberator to none for the reward maximizer. The consensus action matches the action recorded in the primary collection in 88\% of cells (106 of 120). Agreement falls to 77\% if invalid replies are coded as invalid in the repeats but as repaired actions in the primary collection. A companion measure covers all 19 analyzed agents, including the four unavailable for the seven-repeat study: the twenty screening menus were answered twice at screening and once again during collection, giving three separately recorded responses per configuration and menu without further calls. Mean stability on that measure is 0.85, and the five agents perfect on all twenty menus are three Anthropic and two xAI agents.

The eight menus used for these repeats were selected using regret distance under shifted deployment. Only one also appears in the case-study suite, which uses action disagreement under matched deployment. The case-study forecasts use the actions recorded in the primary collection.

\paragraph{Response-process heterogeneity across model families.}
Response-format compliance varies more across model families than across persona instructions. After the permitted retry, responses remained unparseable on 325 of 720 Anthropic screening decisions (45\%), 115 of 720 OpenAI decisions (16\%), and none of 480 xAI decisions. Within Anthropic, the rates are 100\%, 87\%, and 77\% for the step-by-step deliberator, risk-averse selector, and reward maximizer, while the terse answerer and satisficer have rates of 0\% and below 1\% for every provider. The same persona can also induce different actions across model families. Under an identical cost-minimizing instruction, the reasoning release of \texttt{grok-4.20} selects the empty subset in all 1{,}000 of its decisions while the non-reasoning release never does; \texttt{gpt-4o-mini} never selects it in 1{,}000 decisions, and only one other analyzed agent ever selects it, once in 1{,}000 decisions. The oracle chooses the empty subset on only 4.3\% of the shifted deployment menus. These descriptive differences support treating the model-prompt combination, rather than the model or persona alone, as the decision agent.

\section{Language-Model Identifiers}\label{app:llm-ids}

The language-model screening pool uses the dated releases in Table~\ref{tab:llm-identifiers}. For each completed call, the requested release and the provider-returned identifier were recorded and checked for consistency. The screening pool and the final analyzed sample both span all eight releases. The sample contains 19 model-prompt agents, between one and five per release, and covers all six personas.

\begin{table}[!htpb]
\centering
\footnotesize
\setlength{\tabcolsep}{3pt}
\caption{Dated language-model identifiers and the number of model-prompt agents each release contributes to the final analyzed sample.}
\label{tab:llm-identifiers}
\begin{tabular}{lll}
\toprule
Provider & Dated identifier & Agents \\
\midrule
OpenAI & \texttt{gpt-4o-2024-08-06} & 1 \\
OpenAI & \texttt{gpt-4o-mini-2024-07-18} & 5 \\
OpenAI & \texttt{gpt-4.1-2025-04-14} & 2 \\
Anthropic & \texttt{claude-sonnet-4-5-20250929} & 1 \\
Anthropic & \texttt{claude-haiku-4-5-20251001} & 2 \\
Anthropic & \texttt{claude-opus-4-5-20251101} & 1 \\
xAI & \texttt{grok-4.20-0309-non-reasoning} & 4 \\
xAI & \texttt{grok-4.20-0309-reasoning} & 3 \\
\bottomrule
\end{tabular}
\end{table}

\section{Proofs}\label{app:proofs}

\paragraph{Proof of Lemma~\ref{lem:distance-ordering}.}
Fix a deployment menu $m$ and pair $(i,j)$. If $a_i(m)=a_j(m)$, then the agents incur the same task loss and hence the same oracle-relative regret, so $|r_i(m)-r_j(m)|=0$. If $a_i(m)\neq a_j(m)$, then $\mathbf 1\{a_i(m)\neq a_j(m)\}=1$ and $|r_i(m)-r_j(m)|\le1$ because both regrets lie in $[0,1]$. Therefore
\[
|r_i(m)-r_j(m)|
\le
\mathbf 1\{a_i(m)\neq a_j(m)\}
\]
for every menu. Taking expectations under $\nu$ yields $D^{\mathrm{reg}}_{ij}\le D^{\mathrm{act}}_{ij}$. If a benchmark is $\epsilon$-diagnostic under action disagreement, every within-signature pair has $D^{\mathrm{act}}_{ij}\le\epsilon$, and therefore also $D^{\mathrm{reg}}_{ij}\le\epsilon$. \qed

\paragraph{Proof of Proposition~\ref{prop:pairwise-characterization}.}
Suppose first that $S$ is $\epsilon$-diagnostic. If a pair $(i,j)$ with $D_{ij}>\epsilon$ were not separated by any menu in $S$, then $a_i(m)=a_j(m)$ for every $m\in S$, and hence $\sigma_S(i)=\sigma_S(j)$. The maximum in~\eqref{eq:epsilon-diagnostic} for agent $i$ would then be at least $D_{ij}>\epsilon$, contradicting the definition.

Conversely, suppose every pair with $D_{ij}>\epsilon$ is separated by at least one menu in $S$. If $\sigma_S(i)=\sigma_S(j)$, then no selected menu separates $(i,j)$. By contraposition, $D_{ij}\le\epsilon$. This holds for every $j$ sharing agent $i$'s signature, so~\eqref{eq:epsilon-diagnostic} follows. \qed

\paragraph{Proof of Corollary~\ref{cor:regret-prediction}.}
Under regret distance,
\begin{align*}
 |\bar r_i-\bar r_j|
 &=\left|\mathbb E_{m\sim\nu}[r_i(m)-r_j(m)]\right|\\
 &\le \mathbb E_{m\sim\nu}\!
       \left[|r_i(m)-r_j(m)|\right]
=D^{\mathrm{reg}}_{ij}.
\end{align*}
Lemma~\ref{lem:distance-ordering} also bounds this expression by $D^{\mathrm{act}}_{ij}$. If $\sigma_S(i)=\sigma_S(j)$ and $S$ is $\epsilon$-diagnostic, Definition~\ref{def:epsilon-diagnostic} gives $D_{ij}\le\epsilon$. \qed

\paragraph{Proof of Proposition~\ref{prop:score-gap}.}
Let each agent maximize a linear score $\theta^\top x(a)$ over the actions in a menu. Consider two-dimensional feature vectors and agents
\[
 \theta^1=(1,0),\qquad \theta^2=(0,1).
\]
For each test menu $b\in[B]$, create three actions $o_b,u_b,v_b$ with
\[
x(o_b)=(0,0),\qquad x(u_b)=(1,0),\qquad x(v_b)=(0,1).
\]
Agent 1 uniquely chooses $u_b$, while agent 2 uniquely chooses $v_b$. Fix any $c\in(0,1)$ and assign task losses
\[
 \ell_b(o_b)=0,
 \qquad
 \ell_b(u_b)=\ell_b(v_b)=c.
\]
The oracle action is $o_b$, so both agents incur oracle-relative regret $c$ on every test menu. Their complete test-regret vectors are therefore identical, while their action signatures differ in every coordinate.

For the deployment menu, use actions $u_{\mathrm d}$ and $v_{\mathrm d}$ with the same feature vectors as $u_b$ and $v_b$, and set
\[
 \ell_{\mathrm d}(u_{\mathrm d})=0,
 \qquad
 \ell_{\mathrm d}(v_{\mathrm d})=1.
\]
Agent 1 chooses the oracle action $u_{\mathrm d}$ and incurs regret zero. Agent 2 chooses $v_{\mathrm d}$ and incurs regret one. The construction works for every $B\ge1$. \qed

\paragraph{Proof of Proposition~\ref{prop:score-measurable}.}
Fix $M\ge2$ and use two agents with design weights $p_1=p_2=1/2$. Let each agent maximize $\theta^\top x(a)$, with
\[
\theta^1=(1,0),\qquad \theta^2=(0,1).
\]
A \emph{discriminating} candidate menu contains actions $o,u_1,u_2$ with
\[
x(o)=(0,0),\qquad x(u_1)=(1,0),\qquad x(u_2)=(0,1),
\]
and losses $\ell(o)=0$ and $\ell(u_1)=\ell(u_2)=c$ for some $c\in(0,1)$. Agent 1 uniquely selects $u_1$ and agent 2 uniquely selects $u_2$, so the menu separates the pair while both agents incur regret $c$.

A \emph{null} candidate menu contains actions $o,u$ with $x(o)=(0,0)$ and $x(u)=(1,1)$, again with losses $\ell(o)=0$ and $\ell(u)=c$. Both agents uniquely select $u$ and incur regret $c$, so the null menu does not separate them. Let the candidate bank contain one discriminating menu and $M-1$ null menus.

Consider the $M$ relabelings that place the discriminating menu in each possible column. On every relabeling the $2\times M$ regret matrix is identically equal to $c$. A deterministic score-measurable rule with unit budget therefore chooses the same column on every relabeling, or chooses no menu. Hence it selects the discriminating menu on at most one relabeling and leaves the pair unresolved on at least $M-1$ relabelings.

It remains to make that unresolved pair consequential under graded deployment weights. Use one deployment menu with actions $o,d_1,d_2$ having feature vectors $0,e_1,e_2$ and losses
\[
\ell(o)=0,\qquad \ell(d_1)=\frac14,\qquad \ell(d_2)=\frac34.
\]
Agent 1 uniquely selects $d_1$ and agent 2 uniquely selects $d_2$, so $D_{12}=1/2$ under regret distance and
\[
w_{12}=p_1p_2D_{12}>0.
\]
A null candidate menu separates no positive-weight pair and therefore leaves $A(S)=A(\varnothing)$. The discriminating menu separates the only pair and gives $A(S)=0$. It has strictly positive marginal value while every null menu has zero marginal value, so greedy selects it on every relabeling. \qed

\paragraph{Proof of Theorem~\ref{thm:submodular}.}
For each unordered agent pair $q=(i,j)$, let
\[
C_q=\{m\in\mathcal M_{\mathrm{test}}:a_i(m)\neq a_j(m)\}
\]
and define the pair-coverage function
\[
f_q(S)=\mathbf 1\{S\cap C_q\neq\varnothing\}.
\]
Then
\[
F(S)=\sum_{q}w_q f_q(S),
\]
where $w_q=w_{ij}\ge0$. Each $f_q$ is normalized and monotone. To verify submodularity, take $A\subseteq B\subseteq\mathcal M_{\mathrm{test}}$ and $m\notin B$. The marginal gain
\[
f_q(A\cup\{m\})-f_q(A)
\]
is one exactly when $m\in C_q$ and $A\cap C_q=\varnothing$. Whenever the corresponding marginal under $B$ is one, the same two conditions hold for $A$, because $A\subseteq B$. Thus,
\[
f_q(A\cup\{m\})-f_q(A)
 \ge
f_q(B\cup\{m\})-f_q(B).
\]
Nonnegative weighted sums preserve normalization, monotonicity, and submodularity, proving the first claim.

For $B=0$, the approximation claim is immediate. Assume $B\ge1$. For completeness, let $O$ be an optimal set with $|O|\le B$, and let $S_t$ be the greedy set after $t$ selections. Submodularity and monotonicity imply
\begin{align*}
 F(O)-F(S_t)
 &\le F(O\cup S_t)-F(S_t)\\
 &\le \sum_{m\in O\setminus S_t}
       \bigl(F(S_t\cup\{m\})-F(S_t)\bigr)\\
 &\le B\bigl(F(S_{t+1})-F(S_t)\bigr),
\end{align*}
where the last inequality uses the greedy choice. Hence the residual optimality gap contracts according to
\[
F(O)-F(S_{t+1})
 \le \left(1-\frac{1}{B}\right)
      \bigl(F(O)-F(S_t)\bigr).
\]
Iterating for $B$ steps and using $F(S_0)=0$ gives
\[
F(S_B)
 \ge \left[1-\left(1-\frac{1}{B}\right)^B\right]F(O)
 \ge (1-1/e)F(O).
\]
If greedy stops before $B$ selections because every remaining marginal gain is zero, submodularity implies that no superset can improve the objective, so the returned set is already optimal. \qed

\paragraph{Proof of Corollary~\ref{cor:diagnostic-certificate}.}
With threshold weights,
\[
w_{ij}=p_ip_j\mathbf 1\{D_{ij}>\epsilon\},
\]
and $p_i>0$ for every reference agent. Thus, a pair has positive weight exactly when its deployment distance exceeds $\epsilon$. By~\eqref{eq:diagnostic-objective}, $F(S)$ equals the total positive pair weight if and only if $S$ separates every pair with $D_{ij}>\epsilon$. Proposition~\ref{prop:pairwise-characterization} then implies that this condition is equivalent to $S$ being $\epsilon$-diagnostic. Any uncovered positive-weight pair violates the pairwise condition and therefore certifies a remaining ambiguity. \qed

\paragraph{Proof of Theorem~\ref{thm:hardness}.}
We give polynomial-time reductions from weighted maximum coverage and set cover. Consider a weighted maximum-coverage instance with universe $U=\{1,\ldots,n\}$, nonnegative element weights $q_e$, collection $\mathcal C=\{C_1,\ldots,C_M\}$, and budget $B$. For each element $e$, create two deterministic agents $\pi_e^0$ and $\pi_e^1$. Give the pair $(\pi_e^0,\pi_e^1)$ weight $q_e$ and assign weight zero to every other agent pair.

For each set $C_k$, create a binary-action menu $m_k$ with actions $0$ and $1$. Agent $\pi_e^0$ chooses action $0$ on every menu. Agent $\pi_e^1$ chooses action $1$ on $m_k$ if and only if $e\in C_k$, and otherwise chooses action $0$. Therefore, menu $m_k$ separates the positively weighted pair $(\pi_e^0,\pi_e^1)$ exactly when set $C_k$ covers element $e$. For any selected menu set $S$, the objective $F(S)$ is consequently equal to the total weight of the universe elements covered by the corresponding collection of sets. An algorithm that maximizes $F(S)$ under $|S|\le B$ would therefore solve weighted maximum coverage, proving NP-hardness of budgeted benchmark selection.

Using the same construction with every $q_e>0$, a menu collection separates every positively weighted pair if and only if the corresponding sets cover every element of $U$. Finding the smallest such collection would solve set cover. The reductions use only deterministic agents and binary-action menus.

The construction is approximation preserving: a selected menu set has exactly the same objective value as the corresponding selected collection of sets. In particular, taking $q_e=1$ for every element yields the classical Max $k$-Cover problem as a restricted special case. Feige's $(1-1/e)$ approximation threshold for Max $k$-Cover therefore implies that, for every $\delta>0$, a polynomial-time $(1-1/e+\delta)$ approximation for~\eqref{eq:benchmark-design} would imply $\mathrm P=\mathrm{NP}$ \citep{feige1998threshold}. \qed

\paragraph{Proof of Corollary~\ref{cor:test-cover}.}
For every menu $m$, define the subset
\[
C_m=\{(i,j)\in\mathcal P_\epsilon:a_i(m)\neq a_j(m)\}.
\]
By Proposition~\ref{prop:pairwise-characterization}, an $\epsilon$-diagnostic suite is exactly a collection of these subsets whose union is $\mathcal P_\epsilon$. The minimum diagnostic-suite problem is therefore set cover on a universe of $Q$ relevant pairs. Greedy set cover returns a solution of size at most $(1+\ln Q)\operatorname{OPT}_\epsilon$. Since $Q\le\binom{L}{2}<L^2$, this is at most $(1+2\ln L)\operatorname{OPT}_\epsilon$.

When every agent pair is relevant and candidate menus have binary actions, each menu defines a binary test on the agents, and the problem is exactly minimum test collection. The $o(\log L)$ inapproximability therefore follows already from this restricted special case \citep{halldorsson2001approximability}. \qed

\paragraph{Validity of the integer program in~\eqref{eq:exact-ip}.}
Fix any binary menu-selection vector $x$. If pair $(i,j)$ is not separated by a selected menu, then $\sum_m c_{ijm}x_m=0$, and the covering constraint forces $y_{ij}=0$. If the pair is separated, then the sum is at least one, so $y_{ij}=1$ is feasible. Because $w_{ij}\ge0$, an optimum sets $y_{ij}=1$ for every separated positive-weight pair. The objective therefore equals $F(S)$ for the menu set $S=\{m:x_m=1\}$, and the budget constraint enforces $|S|\le B$.

\paragraph{Proof of Proposition~\ref{prop:distance-concentration}.}
Fix a pair $(i,j)$. The random variables $\rho_{m_t}(i,j)$ are i.i.d., lie in $[0,1]$, and have mean $D_{ij}$. Hoeffding's inequality \citep{hoeffding1963probability} gives
\[
 \Pr\!\left(|\widehat D_{ij}-D_{ij}|>\eta\right)
 \le 2e^{-2n\eta^2}.
\]
A union bound over the $\binom{L}{2}$ unordered pairs yields
\[
 \Pr\!\left(
   \max_{i<j}|\widehat D_{ij}-D_{ij}|>\eta
 \right)
 \le 2\binom{L}{2}e^{-2n\eta^2}.
\]
Choosing
\[
 \eta=\sqrt{\frac{\log\!\left(2\binom{L}{2}/\delta\right)}{2n}}
\]
makes the right-hand side equal to $\delta$ and gives~\eqref{eq:uniform-distance-bound}. \qed

\paragraph{Proof of Corollary~\ref{cor:empirical-robustness}.}
Write $\eta_n=\eta_n(\delta)$ and let
\[
z_{ij}(S)=\mathbf 1\!\left\{\exists m\in S: a_i(m)\neq a_j(m)\right\}.
\]
On the event in Proposition~\ref{prop:distance-concentration}, Lipschitz continuity of $g$ gives, for every pair,
\[
|\widehat w_{ij}-w_{ij}|
 \le p_ip_jK_g|\widehat D_{ij}-D_{ij}|
 \le p_ip_jK_g\eta_n.
\]
Therefore, uniformly over all menu sets $S$,
\begin{align*}
 |\widehat F(S)-F(S)|
 &=\left|\sum_{i<j}(\widehat w_{ij}-w_{ij})z_{ij}(S)\right|\\
 &\le K_g\eta_n\sum_{i<j}p_ip_j\\
 &=\frac{K_g\eta_n}{2}
   \left(1-\sum_i p_i^2\right)\\
 &\le \frac{K_g\eta_n}{2}.
\end{align*}
Let $\beta=K_g\eta_n/2$ and $\alpha=1-1/e$. Since $\widehat S_G$ is greedy for $\widehat F$, Theorem~\ref{thm:submodular} gives
\begin{align*}
 F(\widehat S_G)
 &\ge \widehat F(\widehat S_G)-\beta\\
 &\ge \alpha\max_{|S|\le B}\widehat F(S)-\beta\\
 &\ge \alpha\widehat F(S^\star)-\beta\\
 &\ge \alpha F(S^\star)-(1+\alpha)\beta.
\end{align*}
Substituting $\alpha=1-1/e$ and $\beta=K_g\eta_n/2$ yields~\eqref{eq:empirical-greedy-guarantee}. \qed

\paragraph{Threshold stability under a margin.}
Suppose $|D_{ij}-\epsilon|>\eta_n(\delta)$ for every pair. On the event in Proposition~\ref{prop:distance-concentration}, if $D_{ij}>\epsilon$, then
\[
 \widehat D_{ij}
 \ge D_{ij}-\eta_n(\delta)
>\epsilon.
\]
Similarly, if $D_{ij}<\epsilon$, then $\widehat D_{ij}<\epsilon$. Every pair is therefore classified on the same side of the threshold by $D_{ij}$ and $\widehat D_{ij}$. The empirical and population positive-pair sets, and hence their threshold-weighted objectives, coincide.

\paragraph{Proof of Proposition~\ref{prop:open-set-impossibility}.}
Fix any $B\ge1$ and construct a benchmark $S$ of $B$ test menus, each with actions $0$ and $1$. Let reference agent $i$ and two unseen agents $\pi^0,\pi^1$ choose action $0$ on every test menu. Add a second reference agent that chooses action $1$ on the first test menu and action $0$ on the remaining $B-1$ menus. The two reference signatures are distinct, so every reference signature class is a singleton and $S$ is $0$-diagnostic. Both unseen agents match $i$ on $S$ and have novelty zero. On an additional untested menu of zero deployment probability, let $i$ choose action $1$ and both unseen agents choose $0$, so each differs from both references as a policy.

Let the deployment distribution place all mass on a separate menu outside $S$ with the same two actions and losses $\ell(0)=0$ and $\ell(1)=1$. Agent $\pi^0$ chooses action $0$, while $\pi^1$ chooses action $1$. Hence $\bar r_{\pi^0}=0$ and $\bar r_{\pi^1}=1$.

A predictor that observes only the action signature receives the same input from both unseen agents. Without loss of generality its possibly randomized output can be taken to lie in $[0,1]$, because clipping any prediction to $[0,1]$ cannot increase absolute error when the target regret lies in $[0,1]$. Let this clipped output be $Y$. The expected absolute errors on the two agents are
\[
\mathbb E|Y-0|=\mathbb E[Y]
\qquad\text{and}\qquad
\mathbb E|Y-1|=1-\mathbb E[Y].
\]
They sum to one, so at least one is at least $1/2$. Conversely, the constant predictor $Y=1/2$ has absolute error at most $1/2$ for every normalized target in $[0,1]$. Thus the worst-case signature-only bound is tight. More generally, two agents with the same signature have identical regret on $S$ and can differ by at most one elsewhere, so their mean regrets differ by at most $1-\nu(S)$. \qed

\paragraph{Proof of Proposition~\ref{prop:external-proximity}.}
Let $j$ be any reference agent satisfying $\sigma_S(j)=\sigma_S(\pi)=\sigma_S(i)$. Since $S$ is $\epsilon$-diagnostic, $D_{ij}\le\epsilon$. For regret distance, the pointwise triangle inequality gives
\[
|r_\pi(m)-r_j(m)|
 \le |r_\pi(m)-r_i(m)|+|r_i(m)-r_j(m)|.
\]
Taking expectations and applying $D(\pi,i)\le\kappa$,
\[
D(\pi,j)
 \le D(\pi,i)+D_{ij}
 \le \kappa+\epsilon.
\]
The difference in average deployment regret is bounded by the same quantity:
\[
|\bar r_\pi-\bar r_j|
 \le \mathbb E_{m\sim\nu}|r_\pi(m)-r_j(m)|
=D(\pi,j)
 \le\kappa+\epsilon.
\]
This holds for every reference agent $j$ sharing the signature. If $\mathcal C$ denotes that set, then
\[
 \left|
 \bar r_\pi-
 \frac{1}{|\mathcal C|}\sum_{j\in\mathcal C}\bar r_j
 \right|
 \le
 \frac{1}{|\mathcal C|}
 \sum_{j\in\mathcal C}|\bar r_\pi-\bar r_j|
 \le\kappa+\epsilon.
\]
Because $\pi$ shares a reference signature, $q_S(\pi)=0$ and $\mathcal C=\mathcal N_S(\pi)$, so this average is exactly the nearest-signature predictor used in the main text. \qed

\paragraph{Mixture deployment weights.}
An evaluator anticipating either regime can select against a mixture. For $\lambda\in[0,1]$ let $D^{\mathrm{mix}}_{ij}=\lambda D^{\mathrm{match}}_{ij}+(1-\lambda)D^{\mathrm{shift}}_{ij}$. A convex combination of dissimilarities bounded in $[0,1]$ is again bounded in $[0,1]$, so $w^{\mathrm{mix}}_{ij}=p_ip_jg(D^{\mathrm{mix}}_{ij})$ is a valid pair weight, and because $F$ is linear in the pair weights, $F^{\mathrm{mix}}$ is normalized, monotone, and submodular; Theorem~\ref{thm:submodular} applies unchanged. For a fixed $\lambda$, the mixture-weighted dissimilarity for each pair on each sampled template lies in $[0,1]$. With independent template draws, Proposition~\ref{prop:distance-concentration} applies directly across templates, even if outcomes in the two regimes are dependent within a template. To bound all $\lambda$ simultaneously, apply the union bound to the two endpoint estimates for every pair and take convex combinations. This replaces $\log(2\binom{L}{2}/\delta)$ by $\log(4\binom{L}{2}/\delta)$ in the distance bound used by Corollary~\ref{cor:empirical-robustness}. At $L=122$, $n=1{,}000$, and $\delta=0.05$, the bounds round to $0.079$ for a prespecified mixture and $0.082$ uniformly over mixtures.

\begingroup
\section{Additional Analyses}\label{app:additional}

The selector comparisons and sensitivity analyses use the same reference agents, menu banks, and held-out observations as the main experiments. The follow-up language-model study adds three distinct collections: seven repeats on each of three suites, completion of the eleven configurations unfinished in the primary evaluation, and reruns of five configurations with a larger response budget. We report these groups separately. The suite, predictor, and abstention rule were fixed before the follow-up calls. Unless otherwise specified, prediction error is mean absolute error in mean deployment regret.

\begin{figure*}[!t]
\centering
\includegraphics[width=\textwidth]{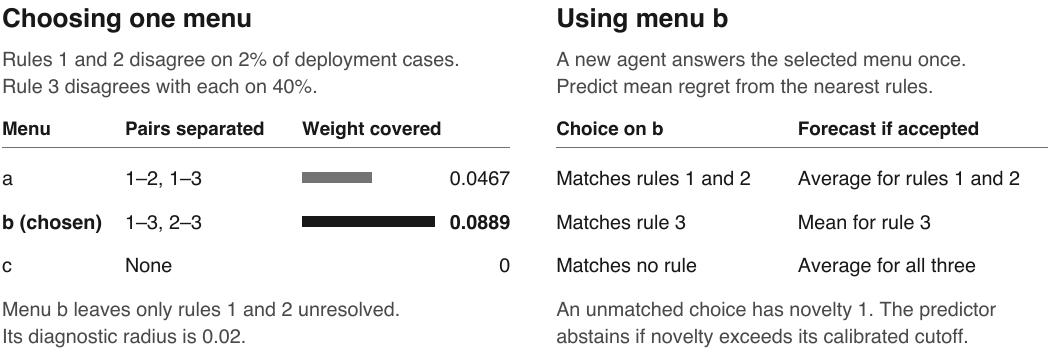}
\caption{Choosing and using a diagnostic benchmark with three equally weighted reference rules. The designer observes the rules on the candidate menus and on a sample from the target workload, then fixes the suite before testing a new agent. Each pair contributes one ninth of its deployment disagreement when separated, so menu $b$ covers more weight than $a$ although each separates two pairs. The radius bounds disagreement among reference rules that agree on $b$ (Definition~\ref{def:epsilon-diagnostic} and Proposition~\ref{prop:pairwise-characterization}). Prediction for a new agent is empirical (Proposition~\ref{prop:open-set-impossibility}).}
\label{fig:schematic}
\end{figure*}

\paragraph{From a reference library to a prediction.}
The worked example and Figure~\ref{fig:schematic} illustrate selection and prediction. The analyses that follow compare selectors using a common predictor, vary the reference library and menu bank, and examine how scoring invalid replies and repeating calls affect the language-model results.

\paragraph{A worked example.}
Consider three reference agents with equal priors $p_i=1/3$ and deployment distances $D_{12}=0.02$ and $D_{13}=D_{23}=0.40$: agents 1 and 2 behave almost alike in deployment and agent 3 differs from both. Graded weights give $w_{12}=0.0022$ and $w_{13}=w_{23}=0.0444$. Suppose the bank holds three menus. On menu $a$ agent 1 chooses differently from agents 2 and 3, so $a$ separates the pairs $(1,2)$ and $(1,3)$; on menu $b$ agent 3 chooses differently from agents 1 and 2, so $b$ separates $(1,3)$ and $(2,3)$; on menu $c$ all three agents choose alike, so $c$ separates no pair. With a budget of one menu, RuleReveal selects $b$, whose covered weight $0.0889$ exceeds the $0.0467$ of $a$; $c$ covers nothing. The remaining signature class is $\{1,2\}$, so $A(\{b\})=0.0022$ and the diagnostic radius is $\epsilon(\{b\})=0.02$: agents that the benchmark cannot tell apart differ by at most $0.02$ in deployment. Unweighted coverage counts separated pairs and is indifferent between $a$ and $b$, each of which separates two; choosing $a$ leaves the pair $(2,3)$ unresolved and a radius of $0.40$. A new agent that answers menu $b$ as agents 1 and 2 do is predicted to have the average of their deployment regrets; one that answers as agent 3 does receives agent 3's regret; and one whose answer matches no reference agent has novelty one, the signal on which the abstention rule acts. The example also shows what the guarantee does not cover: nothing about menu $b$ certifies the deployment behavior of an agent outside the three references.

\paragraph{One predictor on the suites of seven selectors.}
The comparison between action signatures and regret vectors in the main text holds the suite fixed and therefore cannot show whether the selector matters. Here the suite varies and the predictor is fixed. Each selector chooses $B$ menus from the same 500-menu candidate bank, and the nearest-signature predictor of the main text is applied to every suite with the same 122 reference agents, the same deployment targets, and the same test agents. Random selection is averaged over 100 budget-matched draws. Table~\ref{tab:xsel-full} reports every selector under both readouts and in three strata at $B=8$, and Table~\ref{tab:xsel-budgets} reports budgets four and sixteen.

\begin{table*}[!t]
\centering\small
\setlength{\tabcolsep}{5pt}
\caption{Held-out error by selector at $B=8$ ($\times10^{-3}$). Every selector's eight menus are scored by the same nearest-signature predictor, with action signatures (left) or regret vectors on the same menus (right). Bold marks the lowest error in each column of each block. Agent counts are for subset selection / scheduling.}
\label{tab:xsel-full}
\begin{tabular}{@{}l rrrr rrrr@{}}
\toprule
 & \multicolumn{4}{c}{Action-signature readout} & \multicolumn{4}{c}{Regret-vector readout} \\
\cmidrule(lr){2-5}\cmidrule(l){6-9}
 & \multicolumn{2}{c}{Subset} & \multicolumn{2}{c}{Scheduling} & \multicolumn{2}{c}{Subset} & \multicolumn{2}{c}{Scheduling} \\
Selector & Match. & Shift. & Match. & Shift. & Match. & Shift. & Match. & Shift. \\
\midrule
\multicolumn{9}{@{}l}{\emph{Represented-family test agents (56 / 55)}} \\
RuleReveal & 2.51 & \textbf{2.70} & \textbf{1.17} & \textbf{1.01} & 2.66 & \textbf{2.18} & \textbf{1.14} & \textbf{0.98} \\
Unweighted coverage & 2.64 & 4.45 & 1.34 & 1.37 & 2.91 & 4.78 & 1.26 & 1.23 \\
Score-profile coreset & \textbf{2.35} & 4.82 & 1.91 & 2.47 & \textbf{2.27} & 4.48 & 2.50 & 2.78 \\
Maximum average regret & 15.71 & 5.77 & 2.36 & 2.12 & 15.56 & 5.50 & 2.36 & 2.10 \\
$k$-center diversity & 13.82 & 7.04 & 1.33 & 1.26 & 13.82 & 7.04 & 1.38 & 1.23 \\
Facility location & 3.38 & 8.17 & 1.63 & 1.64 & 4.10 & 9.93 & 1.63 & 1.64 \\
Random (mean of 100) & 5.51 & 7.23 & 1.91 & 2.24 & 5.53 & 7.30 & 1.97 & 2.25 \\
Library mean (no menus) & 99.93 & 73.56 & 93.62 & 118.49 & \multicolumn{4}{c}{(does not depend on the readout)} \\
\midrule
\multicolumn{9}{@{}l}{\emph{All test agents (60 / 61)}} \\
RuleReveal & 12.91 & 16.55 & 19.15 & 26.12 & 10.24 & \textbf{8.48} & 13.45 & 10.60 \\
Unweighted coverage & 11.86 & \textbf{14.67} & \textbf{15.43} & \textbf{19.41} & 11.23 & 12.75 & 9.79 & 14.86 \\
Score-profile coreset & \textbf{11.75} & 15.17 & 19.36 & 26.17 & 11.44 & 14.55 & 15.92 & 10.09 \\
Maximum average regret & 24.91 & 17.83 & 17.45 & 20.95 & 23.93 & 16.36 & \textbf{8.65} & 16.98 \\
$k$-center diversity & 20.97 & 18.14 & 18.70 & 23.43 & 20.65 & 13.62 & 9.19 & 11.57 \\
Facility location & 11.85 & 16.36 & 19.83 & 26.86 & \textbf{10.22} & 15.10 & 18.61 & \textbf{8.76} \\
Random (mean of 100) & 14.69 & 18.55 & 19.24 & 24.74 & 12.51 & 15.02 & 12.13 & 12.94 \\
Library mean (no menus) & 102.70 & 87.03 & 103.06 & 132.96 & \multicolumn{4}{c}{(does not depend on the readout)} \\
\midrule
\multicolumn{9}{@{}l}{\emph{Outside-family test agents (4 / 6)}} \\
RuleReveal & 158.58 & 210.31 & 183.96 & 256.32 & 116.23 & 96.65 & 126.24 & 98.76 \\
Unweighted coverage & 140.93 & 157.67 & \textbf{144.66} & \textbf{184.82} & 127.69 & 124.35 & 88.02 & 139.83 \\
Score-profile coreset & 143.44 & 160.15 & 179.33 & 243.47 & 139.74 & 155.50 & 138.90 & 77.09 \\
Maximum average regret & 153.84 & 186.64 & 155.69 & 193.59 & 141.23 & 168.34 & \textbf{66.32} & 153.35 \\
$k$-center diversity & \textbf{120.95} & 173.64 & 177.93 & 226.65 & 116.20 & 105.83 & 80.83 & 106.37 \\
Facility location & 130.46 & \textbf{131.08} & 186.65 & 258.09 & \textbf{96.01} & \textbf{87.48} & 174.29 & \textbf{74.02} \\
Random (mean of 100) & 143.24 & 177.05 & 178.05 & 231.07 & 110.20 & 123.12 & 105.27 & 110.95 \\
Library mean (no menus) & 141.43 & 275.62 & 189.63 & 265.57 & \multicolumn{4}{c}{(does not depend on the readout)} \\
\bottomrule
\end{tabular}
\end{table*}

\begin{table}[!t]
\centering\small
\setlength{\tabcolsep}{4pt}
\caption{Represented-family error by selector at budgets four and sixteen ($\times10^{-3}$, action-signature readout).}
\label{tab:xsel-budgets}
\begin{tabular}{@{}lrrrr@{}}
\toprule
 & \multicolumn{2}{c}{Subset} & \multicolumn{2}{c}{Scheduling} \\
\cmidrule(lr){2-3}\cmidrule(l){4-5}
Selector & Match. & Shift. & Match. & Shift. \\
\midrule
\multicolumn{5}{@{}l}{\emph{Budget $B=4$}} \\
RuleReveal & 9.65 & \textbf{7.02} & \textbf{1.49} & 2.30 \\
Unweighted coverage & 9.65 & 12.69 & 1.64 & 2.59 \\
Score-profile coreset & \textbf{7.32} & 10.05 & 2.67 & 3.66 \\
Maximum average regret & 17.97 & 9.60 & 39.80 & 12.91 \\
$k$-center diversity & 16.16 & 18.73 & 1.98 & \textbf{1.41} \\
Facility location & 8.71 & 11.61 & 4.19 & 6.52 \\
Random (mean of 100) & 10.63 & 13.80 & 3.82 & 5.76 \\
\midrule
\multicolumn{5}{@{}l}{\emph{Budget $B=16$}} \\
RuleReveal & 1.59 & 2.90 & 1.07 & \textbf{0.85} \\
Unweighted coverage & \textbf{1.28} & \textbf{2.12} & \textbf{1.03} & 0.93 \\
Score-profile coreset & 2.02 & 3.00 & 1.31 & 1.47 \\
Maximum average regret & 14.05 & 3.49 & 1.53 & 1.49 \\
$k$-center diversity & 1.63 & 2.48 & 1.18 & 1.15 \\
Facility location & 1.78 & 3.65 & 1.45 & 1.33 \\
Random (mean of 100) & 2.76 & 3.77 & 1.30 & 1.24 \\
\bottomrule
\end{tabular}
\end{table}

For represented-family agents at $B=8$, RuleReveal has the lowest error in both shifted cells and in matched scheduling under either readout, and the score-profile coreset has the lowest error in matched subset selection under either readout. RuleReveal is below unweighted coverage in all eight cells, by at most $0.0003$ under matched deployment and by up to $0.0026$ under shifted deployment, and below maximum average regret, $k$-center diversity, and facility location in all eight. It has lower error than between 94 and 100 of the 100 random suites in every cell. Table~\ref{tab:xsel-boot} gives paired bootstrap intervals for two competitors, unweighted coverage and the score-profile coreset. The interval for the difference from unweighted coverage excludes zero for shifted subset selection and, with a lower end of $2\times10^{-6}$, only barely for shifted scheduling; under matched deployment both intervals contain zero, and 18 of the 56 subset agents and 35 of the 55 scheduling agents have equal errors under the two selectors (to within $10^{-12}$). Across the three budgets, two readouts, two domains, and two workloads, seven of the 24 intervals comparing RuleReveal with unweighted coverage exclude zero, each in RuleReveal's favor: shifted subset selection at $B=4$ and $B=8$ under either readout, shifted scheduling at $B=4$ with the regret-vector readout and at $B=8$ with the action readout, and matched scheduling at $B=4$ with the regret-vector readout (difference $0.0003$, interval $[0.00005, 0.0006]$), which is the only case under matched deployment. At $B=16$ no interval excludes zero. The intervals are not adjusted for the number of comparisons.

Across all test agents at $B=8$, unweighted selection gives lower action-based MAE than RuleReveal in all four settings under the primary tie rule. Both maximum average regret and $k$-center diversity also do better in both scheduling settings. Under shifted scheduling even random selection does better ($0.0247$ versus $0.0261$). The outside-family groups contain four and six test agents. RuleReveal ranks last or next to last on each of these groups under the action readout. In matched subset selection, its error on the four agents exceeds that of the library mean ($0.159$ versus $0.141$).

\begin{table}[!t]
\centering\small
\setlength{\tabcolsep}{3pt}
\caption{Paired differences in represented-family error at $B=8$ (competitor minus RuleReveal, $\times10^{-3}$, action readout), with $95\%$ intervals from $20{,}000$ bootstrap resamples of the test agents and the number of agents on which RuleReveal's error is lower / equal / higher.}
\label{tab:xsel-boot}
\begin{tabular}{@{}lrcc@{}}
\toprule
Cell & Diff. & 95\% interval & Lower/eq./higher \\
\midrule
\multicolumn{4}{@{}l}{\emph{Unweighted coverage minus RuleReveal}} \\
Subset, matched & $0.13$ & $[-0.52,\ 0.85]$ & 17 / 18 / 21 \\
Subset, shifted & $1.75$ & $[0.50,\ 3.09]$ & 24 / 15 / 17 \\
Scheduling, matched & $0.17$ & $[-0.16,\ 0.47]$ & 15 / 35 / 5 \\
Scheduling, shifted & $0.36$ & $[0.002,\ 0.707]$ & 15 / 35 / 5 \\
\midrule
\multicolumn{4}{@{}l}{\emph{Score-profile coreset minus RuleReveal}} \\
Subset, matched & $-0.16$ & $[-0.86,\ 0.52]$ & 22 / 9 / 25 \\
Subset, shifted & $2.11$ & $[0.46,\ 3.88]$ & 27 / 7 / 22 \\
Scheduling, matched & $0.74$ & $[0.21,\ 1.27]$ & 34 / 7 / 14 \\
Scheduling, shifted & $1.46$ & $[0.60,\ 2.60]$ & 36 / 8 / 11 \\
\bottomrule
\end{tabular}
\end{table}

\paragraph{Design-objective values for every selector.}
Table~\ref{tab:xsel-design} gives the quantity that RuleReveal optimizes for each selector's eight menus. Each of the 122 reference agents has prior $1/122$, giving $7{,}381$ unordered pairs of distinct agents. The ambiguity of the empty suite, $A(\varnothing)$, is $0.198$ and $0.265$ for matched and shifted subset selection and $0.244$ and $0.303$ for scheduling, and the full 500-menu bank leaves less than $5\times10^{-7}$. RuleReveal's eight menus remove $99.93\%$, $99.95\%$, $99.98\%$, and $99.98\%$ of $A(\varnothing)$ in the four cells. The ratios between selectors that the main text reports are therefore ratios of small residuals: maximum average regret leaves 79 times RuleReveal's residual in matched subset selection and still removes $94\%$ of the initial ambiguity. The ratios describe efficiency on the design objective, and Table~\ref{tab:xsel-full} shows that large differences in $A(S)$ translate into small or no differences in held-out prediction. The 100 random suites in Figure~\ref{fig:efficiency} give shifted residual ratios of $61.7$ and $112.3$. The separate set of 100 random suites in Table~\ref{tab:xsel-design} gives $57.7$ and $104.3$. Against unweighted coverage the difference on the design objective is itself modest. At $B=8$ unweighted coverage leaves $1.00$, $1.43$, $1.33$, and $1.78$ times RuleReveal's residual in the four cells; in matched subset selection the residuals are $1.428\times10^{-4}$ for RuleReveal and $1.430\times10^{-4}$ for unweighted coverage. Across budgets four, eight, and sixteen the ratio is between $1.00$ and $2.72$ in eleven of the twelve combinations of budget and cell. In the twelfth, matched scheduling at $B=16$, it is $0.69$: there unweighted coverage leaves less residual ambiguity than RuleReveal, which is possible because greedy selection is not optimal.

\begin{table*}[!t]
\centering\small
\setlength{\tabcolsep}{6pt}
\caption{Residual deployment-weighted ambiguity $A(S)$ ($\times10^{-4}$) and diagnostic radius $\epsilon(S)$ of each selector's eight-menu suite, evaluated under the weights of the stated target regime. The last row gives means over the 100 random draws.}
\label{tab:xsel-design}
\begin{tabular}{@{}l rr rr rr rr@{}}
\toprule
 & \multicolumn{2}{c}{Subset, matched} & \multicolumn{2}{c}{Subset, shifted} & \multicolumn{2}{c}{Scheduling, matched} & \multicolumn{2}{c}{Scheduling, shifted} \\
\cmidrule(lr){2-3}\cmidrule(lr){4-5}\cmidrule(lr){6-7}\cmidrule(l){8-9}
Selector & $A(S)$ & $\epsilon(S)$ & $A(S)$ & $\epsilon(S)$ & $A(S)$ & $\epsilon(S)$ & $A(S)$ & $\epsilon(S)$ \\
\midrule
RuleReveal & 1.43 & 0.101 & 1.27 & 0.090 & 0.51 & 0.068 & 0.51 & 0.086 \\
Unweighted coverage & 1.43 & 0.139 & 1.82 & 0.173 & 0.67 & 0.085 & 0.90 & 0.161 \\
Score-profile coreset & 33.95 & 0.192 & 47.79 & 0.354 & 133.54 & 0.421 & 160.85 & 0.537 \\
Maximum average regret & 112.92 & 0.905 & 141.95 & 0.577 & 32.47 & 0.506 & 36.73 & 0.431 \\
$k$-center diversity & 55.34 & 0.684 & 60.51 & 0.443 & 26.87 & 0.169 & 32.81 & 0.254 \\
Facility location & 16.54 & 0.281 & 22.52 & 0.455 & 118.13 & 0.404 & 137.32 & 0.462 \\
Random (mean of 100) & 49.27 & 0.344 & 73.38 & 0.465 & 42.96 & 0.319 & 52.92 & 0.391 \\
\bottomrule
\end{tabular}
\end{table*}

\paragraph{Separated deployment samples.}
In the main analysis the pair weights and the prediction targets are computed from the same $1{,}000$ deployment menus per regime. To separate them we split the deployment templates into two halves at random, 100 times. In each split and fold, one half supplies the pair distances, the design weights, and the reference agents' mean regrets, and the other half supplies the held-out targets; each agent's error is averaged over the two folds. RuleReveal is reselected on every construction half. Unweighted coverage and the four other deterministic selectors do not use deployment data, so each has the same suite in every split, and random selection uses 100 draws. Table~\ref{tab:xsel-split} gives the mean over splits and the number of splits in which each selector is lowest. These represented-family errors under the action readout are larger than the corresponding ones in Table~\ref{tab:xsel-full} for every selector. Targets and reference means estimated from 500 menus are noisier, which can contribute, but the comparison does not isolate that cause. RuleReveal is lowest in 100, 99, and 100 of the 100 splits for shifted subset selection, matched scheduling, and shifted scheduling, and in 10 for matched subset selection, where the score-profile coreset is lowest in the other 90. Against unweighted coverage alone, RuleReveal has the lower error in all 100 splits in each of those three cells and in 32 of the 100 in matched subset selection, where its mean error is the higher of the two ($0.0041$ against $0.0040$). All 100 splits reuse the same bank of deployment templates. They measure sensitivity to the partition within that bank.

\begin{table*}[!t]
\centering\small
\setlength{\tabcolsep}{6pt}
\caption{Separated deployment samples at $B=8$ (represented-family agents, action readout): mean error over 100 random template splits ($\times10^{-3}$) and the number of splits in which the selector has the lowest error of the seven.}
\label{tab:xsel-split}
\begin{tabular}{@{}l rr rr rr rr@{}}
\toprule
 & \multicolumn{2}{c}{Subset, matched} & \multicolumn{2}{c}{Subset, shifted} & \multicolumn{2}{c}{Scheduling, matched} & \multicolumn{2}{c}{Scheduling, shifted} \\
\cmidrule(lr){2-3}\cmidrule(lr){4-5}\cmidrule(lr){6-7}\cmidrule(l){8-9}
Selector & Mean & Lowest & Mean & Lowest & Mean & Lowest & Mean & Lowest \\
\midrule
RuleReveal & 4.08 & 10 & 4.98 & 100 & 3.64 & 99 & 4.02 & 100 \\
Unweighted coverage & 3.96 & 0 & 6.19 & 0 & 3.79 & 0 & 4.34 & 0 \\
Score-profile coreset & 3.60 & 90 & 6.51 & 0 & 4.29 & 0 & 5.34 & 0 \\
Maximum average regret & 16.32 & 0 & 7.14 & 0 & 4.70 & 0 & 4.98 & 0 \\
$k$-center diversity & 14.49 & 0 & 8.56 & 0 & 3.72 & 1 & 4.18 & 0 \\
Facility location & 4.59 & 0 & 9.77 & 0 & 4.03 & 0 & 4.54 & 0 \\
Random (mean of 100) & 6.63 & 0 & 8.83 & 0 & 4.19 & 0 & 4.93 & 0 \\
\bottomrule
\end{tabular}
\end{table*}

\paragraph{Leave-one-family-out.}
The reference library of each domain contains three broad families: linear-utility policies (98 agents, comprising the linear scorers and the policies that omit objective components), threshold rules (18 agents), and learned policies (6 agents). For each family with held-out test agents, we remove every reference agent and every calibration agent of that family, reselect the eight menus from the remaining library, recalibrate the cutoff on the remaining calibration agents, and predict the family's test agents. When greedy coverage saturates before eight menus, we fill the remaining slots in candidate-bank order. For example, when the subset linear-utility family is removed, greedy selects five menus under matched deployment and six under shift before the remaining slots are filled. Two controls use the same test agents: the intact library, and ten random removals of the same number of reference agents that each retain at least one member of the family. The learned-policy family has no independent test agent in subset selection and one in scheduling. The test split counts that agent among the six outside-family scheduling agents, so the 55 represented-family scheduling test agents are the $9+46$ of the other two families. Its error is below $0.0001$, so the outside-family scheduling errors reported in this paper average five dispatch heuristics with one accurately predicted learned policy; over the five heuristics alone, RuleReveal's matched-deployment error at eight menus is $0.221$, not $0.184$, and novelty separates the five from the other 56 scheduling test agents with AUROC $1.00$, where the main text reports $0.90$ for the six.

\begin{table*}[!t]
\centering\small
\setlength{\tabcolsep}{5pt}
\caption{Leave-one-family-out at $B=8$ (RuleReveal, action readout). $n$ is the number of test agents of the removed family and $L$ the number of reference agents left. Error on those test agents is given with the family removed, with the intact library, with a size-matched random removal (mean of ten), and for the library mean of the reduced library. The last three columns give the number accepted by the recalibrated cutoff and the errors of accepted and abstained agents. A dash marks an empty group. Removing the subset linear-utility family leaves eight calibration agents, below the required ten. The rule then abstains on all 44 test agents in both regimes.}
\label{tab:lofo}
\begin{tabular}{@{}lll rr rrrr rrr@{}}
\toprule
 & & & & & \multicolumn{4}{c}{Error on the removed family's test agents} & \multicolumn{3}{c}{Recalibrated abstention} \\
\cmidrule(lr){6-9}\cmidrule(l){10-12}
Domain & Family removed & Target & $n$ & $L$ & Removed & Intact & Size-matched & Library mean & Accepted & Acc. & Abst. \\
\midrule
Subset & Threshold rules & matched & 12 & 104 & 0.0217 & 0.0027 & 0.0022 & 0.0667 & 5 & 0.0192 & 0.0234 \\
Subset & Threshold rules & shifted & 12 & 104 & 0.0438 & 0.0030 & 0.0040 & 0.0256 & 3 & 0.0667 & 0.0362 \\
Subset & Linear utility & matched & 44 & 24 & 0.0683 & 0.0024 & 0.0170 & 0.0737 & 0 & -- & 0.0683 \\
Subset & Linear utility & shifted & 44 & 24 & 0.0467 & 0.0026 & 0.0120 & 0.0709 & 0 & -- & 0.0467 \\
\midrule
Scheduling & Threshold rules & matched & 9 & 104 & 0.1898 & 0.0001 & 0.0001 & 0.0608 & 1 & 0.0132 & 0.2119 \\
Scheduling & Threshold rules & shifted & 9 & 104 & 0.1816 & 0.0000 & 0.0000 & 0.2336 & 0 & -- & 0.1816 \\
Scheduling & Linear utility & matched & 46 & 24 & 0.0550 & 0.0014 & 0.0245 & 0.0963 & 24 & 0.0023 & 0.1125 \\
Scheduling & Linear utility & shifted & 46 & 24 & 0.0324 & 0.0012 & 0.0187 & 0.1543 & 20 & 0.0010 & 0.0566 \\
Scheduling & Learned policies & matched & 1 & 116 & 0.0001 & 0.0000 & 0.0000 & 0.0722 & 1 & 0.0001 & -- \\
Scheduling & Learned policies & shifted & 1 & 116 & 0.0001 & 0.0000 & 0.0000 & 0.0891 & 1 & 0.0001 & -- \\
\bottomrule
\end{tabular}
\end{table*}

Table~\ref{tab:lofo} shows that prediction depends on the library containing the evaluated agent's family. Removing the threshold rules or the linear-utility family raises error on that family's test agents from at most $0.003$ to between $0.022$ and $0.190$. For the threshold rules the size-matched controls differ from the intact errors by at most $0.0011$, much less than the increase after family removal. For the linear-utility family, removing 98 reference agents at random while keeping some members already raises error to between $0.0120$ and $0.0245$, and removing the family raises it to between $0.032$ and $0.068$. In two of the eight cells, the threshold rules under shifted subset selection and under matched scheduling, the nearest-signature prediction is worse than the mean of the reduced library. The single learned scheduling policy is still predicted within $0.0001$ after its family is removed, which is one agent and supports no conclusion.

Abstention compensates only in part. In scheduling it rejects eight of the nine threshold-rule agents under matched deployment and all nine under shifted deployment, and among the linear-utility agents the accepted ones have error at most $0.0023$ against $0.057$ to $0.113$ for the abstained ones. In subset selection the screen fails for the threshold rules: the five agents accepted under matched deployment have error $0.019$, close to the $0.023$ of the seven abstained agents, and under shifted deployment all three accepted agents have errors above $0.05$. Proposition~\ref{prop:open-set-impossibility} anticipates this case: a signature near the library does not certify deployment behavior. Keeping the intact-library suite and removing the family only from the prediction library gives errors on the removed family between $0.008$ and $0.178$ under matched deployment and between $0.030$ and $0.182$ under shifted deployment. In seven of the eight cells the increase with the suite held fixed is at least nine tenths of the increase after reselection, so there the loss comes from the missing reference agents and not from the reselected menus. The exception is the threshold rules in matched subset selection, where the fixed suite gives $0.008$ and reselection $0.022$, so most of that increase comes with the reselected menus. With the action readout, unweighted selection gives lower error on the removed family than RuleReveal in three of the four matched-deployment cells ($0.155$ against $0.190$ for the scheduling threshold rules, and $0.015$ against $0.022$ and $0.067$ against $0.068$ in subset selection); in the other five cells it is higher in four and equal in one. With the regret-vector readout, unweighted coverage is lower in six of the eight cells, by as much as $0.090$ ($0.108$ against $0.198$ for the scheduling threshold rules under shifted deployment). On RuleReveal's own suite the regret-vector readout has the lower error in five of the eight cells: it lowers the matched scheduling threshold-rule error from $0.190$ to $0.066$, just above the library mean, and is within $0.02$ of the action readout in the other seven. Over both selectors and both readouts the errors on the removed family lie between $0.010$ and $0.198$; those tables, and folds for finer family definitions, are in the code and data supplement.

\paragraph{Library size.}
Table~\ref{tab:libsize} repeats suite selection and prediction with random subsets of the reference library. With 32 reference agents the median error is about four times the full-library error in subset selection and about twelve times in scheduling. Unweighted coverage, run on the same subsets, has the lower median represented-family error under the action readout in four of the twelve cells with fewer than 122 reference agents (matched scheduling with 32 and with 64, shifted scheduling with 64, and matched subset selection with 64), so RuleReveal's small advantage at eight menus is not stable as the library shrinks. One mask depends on an exact tie in greedy gain that the implementation breaks by floating-point rounding; resolving it the other way changes no median.

\begin{table}[!t]
\centering\small
\setlength{\tabcolsep}{4pt}
\caption{Library size under matched deployment at $B=8$: median over 20 random subsets of the reference library of the represented-family error, and of $A(S)$ ($\times10^{-4}$) and $\epsilon(S)$ measured on all 122 reference agents. The last row is the full library, a single case.}
\label{tab:libsize}
\begin{tabular}{@{}r rrr rrr@{}}
\toprule
 & \multicolumn{3}{c}{Subset} & \multicolumn{3}{c}{Scheduling} \\
\cmidrule(lr){2-4}\cmidrule(l){5-7}
$L$ & Error & $A(S)$ & $\epsilon(S)$ & Error & $A(S)$ & $\epsilon(S)$ \\
\midrule
32 & 0.0110 & 4.68 & 0.214 & 0.0146 & 2.40 & 0.126 \\
64 & 0.0054 & 2.71 & 0.214 & 0.0037 & 0.90 & 0.082 \\
96 & 0.0028 & 1.58 & 0.127 & 0.0013 & 0.65 & 0.074 \\
122 & 0.0025 & 1.43 & 0.101 & 0.0012 & 0.51 & 0.068 \\
\bottomrule
\end{tabular}
\end{table}

\paragraph{Distance to the library and the proximity bound.}
Represented-family test agents are close to the library in deployment. Their median regret distance to the nearest reference agent is $0.00045$ in subset selection and $0.00008$ in scheduling under matched deployment, with 90th percentiles $0.0021$ and $0.0010$; under shifted deployment the medians are $0.00069$ and $0.00012$. These are global nearest-reference distances. That nearest reference may take different actions on the selected suite, and a small regret distance need not mean that its policy duplicates the test agent. Proposition~\ref{prop:external-proximity} bounds the prediction error of an agent that shares a signature with a reference agent by $\epsilon+\kappa$. With $\epsilon$ the regret-distance radius of the suite and $\kappa$ the smallest regret distance to a reference agent with the same signature, the bound holds for all 156 agent-regime cases with an exact signature match (34 and 40 in subset selection, 41 and 41 in scheduling). For a new agent, applying the bound requires evidence about $\kappa$ beyond the observed signature.

\paragraph{Wrong-regime penalty in both directions, and mixtures.}
The main text reports the cost of selecting with matched weights when deployment is shifted. Table~\ref{tab:wrong-regime} adds the reverse direction and the regret-distance specification. Under action distance the penalty is at least one in every cell and equals one in scheduling through budget eight, where the two suites coincide. Under regret distance in scheduling, selecting with shifted weights when deployment is matched leaves less residual ambiguity than selecting with the matched weights at budgets four and eight (ratios $0.63$ and $0.78$), which can happen because greedy selection is not optimal. We also select with the mixture distance $\lambda D^{\mathrm{match}}+(1-\lambda)D^{\mathrm{shift}}$ for $\lambda\in\{0,0.25,0.5,0.75,1\}$ and evaluate under the same mixture. Under action distance the mixture-weighted suite leaves no more residual ambiguity than either single-regime suite in 28 of the 30 domain, budget, and $\lambda$ cells; the two exceptions are subset selection at budget four with $\lambda=0.25$ and $0.5$. Unweighted coverage leaves less residual ambiguity than the mixture-weighted suite in four of the 30 cells (those two, and scheduling at budget sixteen with $\lambda=0.75$ and $1$) and has the lower represented-family error under the action readout in seven. In held-out prediction at eight menus, selecting with matched weights and evaluating under shifted deployment gives represented-family error $0.0044$ in subset selection, against $0.0027$ with shifted weights and $0.0045$ for unweighted coverage. In scheduling the two weightings select the same eight menus, so the margin over unweighted coverage there ($0.0010$ against $0.0014$) cannot be attributed to adapting the weights to the shift. Here $\lambda$ is a mixture proportion and not a severity of the shift, and the collected data contain no continuous sweep of shift severity.

\begin{table}[!t]
\centering\small
\setlength{\tabcolsep}{4pt}
\caption{Wrong-regime penalty: residual ambiguity under the target regime after selecting with the other regime's weights, divided by the residual after selecting with the target's own weights.}
\label{tab:wrong-regime}
\begin{tabular}{@{}lllrrr@{}}
\toprule
Distance & Domain & Target & $B=4$ & $B=8$ & $B=16$ \\
\midrule
Action & Subset & shifted & 1.20 & 1.56 & 3.34 \\
Action & Subset & matched & 1.76 & 5.95 & 5.36 \\
Action & Scheduling & shifted & 1.00 & 1.00 & 2.02 \\
Action & Scheduling & matched & 1.00 & 1.00 & 1.13 \\
\midrule
Regret & Subset & shifted & 1.95 & 1.34 & 2.22 \\
Regret & Subset & matched & 4.68 & 8.39 & 46.35 \\
Regret & Scheduling & shifted & 2.42 & 1.79 & 1.45 \\
Regret & Scheduling & matched & 0.63 & 0.78 & 1.04 \\
\bottomrule
\end{tabular}
\end{table}

\paragraph{Composition of the candidate bank.}
Half of the 500 candidate menus are drawn from the matched configuration and half from the shifted one, so the selector could benefit simply from having shifted-origin menus available. Table~\ref{tab:bank} restricts RuleReveal to either half. With only matched-origin candidates, shifted-deployment error more than doubles ($0.0027$ to $0.0060$ in subset selection and $0.0010$ to $0.0021$ in scheduling) and residual ambiguity is two to three times larger, while matched-deployment error changes little. Part of the benefit under shifted deployment therefore comes from the bank containing shifted-origin menus and not from the weighting alone. Learned policies were fitted on the first 250 candidate menus, which are the matched-origin half, so the shifted-origin restriction also removes every overlap between selected menus and training menus; with it, matched-deployment error stays at $0.0012$ in scheduling and rises to $0.011$ in subset selection. On the two restricted banks unweighted coverage leaves less residual ambiguity than RuleReveal in four of the eight cells (as little as $0.66$ times, in matched scheduling with matched-origin candidates), although its represented-family error under the action readout is higher in all eight.

\begin{table}[!t]
\centering\small
\setlength{\tabcolsep}{3.5pt}
\caption{RuleReveal restricted to one half of the candidate bank ($B=8$; selection weights and targets from the same regime). Error is for represented-family agents; $A(S)$ is $\times10^{-4}$ on the common weights; the last column counts selected menus of matched / shifted origin.}
\label{tab:bank}
\begin{tabular}{@{}llrrr@{}}
\toprule
Cell & Candidates & Error & $A(S)$ & Origin \\
\midrule
Subset, matched & full bank & 0.0025 & 1.43 & 4 / 4 \\
 & matched-origin & 0.0021 & 2.08 & 8 / 0 \\
 & shifted-origin & 0.0110 & 8.59 & 0 / 8 \\
Subset, shifted & full bank & 0.0027 & 1.27 & 1 / 7 \\
 & matched-origin & 0.0060 & 3.02 & 8 / 0 \\
 & shifted-origin & 0.0027 & 1.34 & 0 / 8 \\
\midrule
Scheduling, matched & full bank & 0.0012 & 0.51 & 3 / 5 \\
 & matched-origin & 0.0014 & 1.48 & 8 / 0 \\
 & shifted-origin & 0.0012 & 1.14 & 0 / 8 \\
Scheduling, shifted & full bank & 0.0010 & 0.51 & 3 / 5 \\
 & matched-origin & 0.0021 & 1.55 & 8 / 0 \\
 & shifted-origin & 0.0011 & 1.06 & 0 / 8 \\
\bottomrule
\end{tabular}
\end{table}

\paragraph{Near-equal benchmark scores and deployment regret.}
Proposition~\ref{prop:score-gap} is a worst-case construction, and we examined two approximate score-equivalence criteria among test-agent pairs. Two agents are called score-tied when their mean regrets over the eight selected menus differ by at most $0.01$. Under matched deployment, 536 of the $1{,}770$ pairs of subset test agents and 446 of the $1{,}830$ pairs of scheduling test agents are score-tied. Of these, $83\%$ and $64\%$ choose different actions on more than a tenth of the 500 candidate menus, but only 2 ($0.4\%$) and 9 ($2.0\%$) differ in deployment regret by more than $0.05$. Under shifted deployment the counts are 8 of 286 ($2.8\%$) in subset selection and 7 of 446 ($1.6\%$) in scheduling, and with a score tolerance of $0.02$ the subset count is 35 of 448 ($7.8\%$). Under the criterion closer to Proposition~\ref{prop:score-gap}, per-menu regret vectors on the eight menus within $0.01$ in mean absolute difference (157 and 385 pairs under matched deployment, 164 and 385 under shifted deployment), none of these pairs differs in deployment regret by more than $0.05$. Nearly equal aggregate scores thus routinely hide different behavior in these domains, yet the behavioral difference seldom becomes a large difference in deployment regret. Pairs are not independent, and these frequencies describe this synthetic testbed and not real-world prevalence.

\paragraph{External algorithms by selector.}
At eight menus, action-based prediction error for the external optimizers ranges from $0.063$ to $0.225$ across selectors and workloads (Table~\ref{tab:external-selectors}). RuleReveal is lowest in matched subset selection and third in shifted subset selection, and it has the highest error of the seven selectors in both scheduling cells, where it is also above the library mean. In both subset cells its error is below that of unweighted coverage ($0.072$ against $0.079$ and $0.088$); these are point estimates for 24 agents, without uncertainty intervals. The orderings also depend on the budget: at sixteen menus under shifted deployment RuleReveal's error for the scheduling algorithms is below that of unweighted coverage ($0.197$ against $0.215$), while under matched deployment it is above the library mean at budgets four and sixteen as well ($0.177$ and $0.190$ against $0.170$). For both populations, at all three budgets and under both deployments, the regret-vector readout on RuleReveal's menus has lower error than the action readout ($0.05$ to $0.14$ against $0.07$ to $0.22$). Finally, among the agents on which the calibrated rule of the main text abstains, the nearest-signature prediction is worse than the library mean, which uses no menus: $0.111$ against $0.096$ for the nine subset algorithms, $0.203$ against $0.182$ for the 13 scheduling algorithms, and $0.400$ against $0.381$ for the 16 language-model configurations. The same holds for the abstained outside-family test agents ($0.275$ against $0.244$ for two subset agents and $0.221$ against $0.214$ for the five scheduling heuristics); for the two accepted outside-family subset agents the library mean is also slightly lower ($0.039$ against $0.042$). Across the accepted external groups, mean error is lower with the signature predictor ($0.048$ versus $0.121$, $0.007$ versus $0.014$, and $0.019$ versus $0.290$, respectively). This pattern holds at the group level. The cutoff gives no individual accuracy guarantee.

\begin{table}[!t]
\centering\small
\setlength{\tabcolsep}{4pt}
\caption{External optimization algorithms (24 subset, 14 scheduling): error by selector at $B=8$, action readout, without abstention. Bold marks the lowest selector in each column.}
\label{tab:external-selectors}
\begin{tabular}{@{}lrrrr@{}}
\toprule
 & \multicolumn{2}{c}{Subset} & \multicolumn{2}{c}{Scheduling} \\
\cmidrule(lr){2-3}\cmidrule(l){4-5}
Selector & Match. & Shift. & Match. & Shift. \\
\midrule
RuleReveal & \textbf{0.072} & 0.072 & 0.189 & 0.225 \\
Unweighted coverage & 0.079 & 0.088 & 0.178 & 0.202 \\
Score-profile coreset & 0.078 & \textbf{0.063} & 0.170 & 0.205 \\
Maximum average regret & 0.113 & 0.077 & \textbf{0.133} & \textbf{0.131} \\
$k$-center diversity & 0.092 & 0.073 & 0.181 & 0.206 \\
Facility location & 0.078 & 0.073 & 0.168 & 0.192 \\
Random (mean of 100) & 0.078 & 0.069 & 0.174 & 0.204 \\
Library mean (no menus) & 0.112 & 0.136 & 0.170 & 0.214 \\
\bottomrule
\end{tabular}
\end{table}

\paragraph{Tie handling.}
The action readout can change when the evaluated agent uses a different convention for tied actions. When only the held-out agents choose the lexicographically last co-optimal action on the suite, the scheduling error for represented-family agents rises from $0.0012$ to $0.0088$ under matched deployment and from $0.0010$ to $0.0134$ under shifted deployment, whereas the stored regret vectors and targets are held fixed in this sensitivity check. The increase is the largest among the seven selectors, and RuleReveal then has the highest error of the seven in both scheduling cells (unweighted coverage: $0.0046$ and $0.0065$). Applying one alternative tie rule consistently to the library and the held-out agents, which can also change the selected menus and so both readouts, changes five of 96 represented-family orderings between RuleReveal and another selector, all in the fourth decimal. In the other two strata, which depend on the four and six outside-family agents, it changes 41 of 192 orderings, in both directions. Across all test agents under the action readout, RuleReveal's error falls below that of unweighted coverage in matched scheduling under one alternative rule ($0.0178$ against $0.0186$) and in shifted subset selection under the other ($0.0130$ against $0.0147$), so under either alternative rule unweighted coverage is lower in three of the four cells, not in all four. Independently implemented agents, including the external algorithms and the language models, need not share the library's tie rule, which is a limitation of action signatures as a readout. The numerical libraries of different machines also resolve a few exact ties differently: rebuilding the scheduling matrices on a second platform leaves 33 of the 36 scheduling suites (six deterministic selectors, two deployments, three budgets) unchanged and moves no error by more than $1.2\times10^{-5}$, which changes the shifted-scheduling margin from $0.0004$ to $0.0003$.

\paragraph{Looseness of the finite-sample term.}
With $n=1{,}000$ deployment menus, $L=122$, and $\delta=0.05$, $\eta_n(\delta)\approx0.079$ and the additive term of~\eqref{eq:empirical-greedy-guarantee} with $K_g=1$ rounds to $0.065$. Since $A(\varnothing)$ is at most $0.303$ and the eight-menu residuals are near $10^{-4}$, the finite-sample guarantee is far from tight at this scale. As the number of i.i.d. deployment menus grows, the bound gives uniform consistency for the estimated graded weights. The bootstrap instead measures how achieved value changes when the observed bank is resampled.

\paragraph{Language-model agents under the invalid-action coding.}
Table~\ref{tab:llm-strict} lists, for each of the 19 analyzed configurations, the share of its $1{,}000$ decisions that the stated rule codes as invalid, and its case-study novelty, deployment regret, and prediction error under both the software's repaired-action coding and the stated invalid-action rule. The accept or abstain decision is unchanged for all 19, as are the three accepted configurations and their error of $0.019$. Two configurations change novelty, four change signature, and twelve change deployment regret; the two step-by-step deliberator configurations, with $86\%$ invalid decisions, account for most of the change. The abstained-agent error rises from $0.338$ to $0.400$, the mean deployment regret of the 19 from $0.385$ to $0.441$, and the error over all 19 from $0.287$ to $0.340$. On the shifted action suite, two of 19 are accepted with error $0.008$ under both codings and abstained error rises from $0.256$ to $0.343$; on the unweighted suite one is accepted with error $0.004$ and abstained error rises from $0.306$ to $0.358$. Over all 19 configurations without abstention, the error on the unweighted suite is $0.3397$ under the stated rule, against $0.3401$ on the case-study suite; under the repaired coding the two were $0.290$ and $0.287$, so the invalid-action rule removes the small advantage of the case-study suite.

\begin{table*}[!t]
\centering\small
\setlength{\tabcolsep}{3.5pt}
\caption{The 19 analyzed language-model configurations on the case-study suite (subset selection, matched deployment, $B=8$, cutoff of three mismatches). Invalid is the percentage of the configuration's $1{,}000$ decisions that are unparseable after the retry or exceed capacity. Each pair of columns gives the value under the software's repaired-action coding and the stated invalid-action rule.}
\label{tab:llm-strict}
\begin{tabular}{@{}ll r rr rr rr l@{}}
\toprule
 & & & \multicolumn{2}{c}{Novelty (of 8)} & \multicolumn{2}{c}{Deployment regret} & \multicolumn{2}{c}{Prediction error} & \\
\cmidrule(lr){4-5}\cmidrule(lr){6-7}\cmidrule(lr){8-9}
Model & Persona & Invalid (\%) & Repaired & Stated & Repaired & Stated & Repaired & Stated & Decision \\
\midrule
\texttt{gpt-4o} & satisficer & 1.9 & 6 & 6 & 0.440 & 0.446 & 0.329 & 0.335 & abst. \\
\texttt{gpt-4o-mini} & cost minimizer & 0.3 & 6 & 6 & 0.395 & 0.395 & 0.351 & 0.351 & abst. \\
\texttt{gpt-4o-mini} & deliberative & 86.4 & 7 & 8 & 0.584 & 0.876 & 0.567 & 0.801 & abst. \\
\texttt{gpt-4o-mini} & risk-averse & 0.3 & 4 & 4 & 0.292 & 0.292 & 0.248 & 0.248 & abst. \\
\texttt{gpt-4o-mini} & satisficer & 5.7 & 6 & 6 & 0.474 & 0.498 & 0.363 & 0.387 & abst. \\
\texttt{gpt-4o-mini} & terse & 4.9 & 7 & 7 & 0.357 & 0.383 & 0.290 & 0.316 & abst. \\
\texttt{gpt-4.1} & deliberative & 86.3 & 6 & 7 & 0.563 & 0.868 & 0.550 & 0.853 & abst. \\
\texttt{gpt-4.1} & terse & 8.0 & 5 & 5 & 0.174 & 0.237 & 0.159 & 0.221 & abst. \\
\texttt{claude-sonnet-4-5} & terse & 7.8 & 4 & 4 & 0.148 & 0.196 & 0.124 & 0.172 & abst. \\
\texttt{claude-haiku-4-5} & satisficer & 0.0 & 6 & 6 & 0.640 & 0.640 & 0.588 & 0.588 & abst. \\
\texttt{claude-haiku-4-5} & terse & 13.7 & 6 & 6 & 0.182 & 0.277 & 0.158 & 0.253 & abst. \\
\texttt{claude-opus-4-5} & terse & 22.0 & 6 & 6 & 0.139 & 0.311 & 0.111 & 0.283 & abst. \\
\texttt{grok-4.20 (non-reas.)} & cost minimizer & 0.1 & 6 & 6 & 0.441 & 0.441 & 0.396 & 0.396 & abst. \\
\texttt{grok-4.20 (non-reas.)} & risk-averse & 0.8 & 6 & 6 & 0.429 & 0.435 & 0.396 & 0.402 & abst. \\
\texttt{grok-4.20 (non-reas.)} & satisficer & 0.4 & 6 & 6 & 0.651 & 0.654 & 0.475 & 0.478 & abst. \\
\texttt{grok-4.20 (non-reas.)} & terse & 4.4 & 6 & 6 & 0.319 & 0.342 & 0.299 & 0.322 & abst. \\
\texttt{grok-4.20 (reasoning)} & cost minimizer & 0.0 & 0 & 0 & 0.816 & 0.816 & 0.004 & 0.004 & acc. \\
\texttt{grok-4.20 (reasoning)} & reward maximizer & 0.0 & 2 & 2 & 0.140 & 0.140 & 0.029 & 0.029 & acc. \\
\texttt{grok-4.20 (reasoning)} & terse & 0.0 & 2 & 2 & 0.136 & 0.136 & 0.025 & 0.025 & acc. \\
\bottomrule
\end{tabular}
\end{table*}

\paragraph{Repeated responses on the case-study suite.}
The response-stability pass in the original collection used a suite other than the one the case study analyzes. In the follow-up collection, each of the 19 analyzed configurations was called seven more times on every menu of three eight-menu suites: the case-study suite, the shifted action suite, and the unweighted suite. The calls used the same dated model identifiers, prompts, decoding settings, token limits, parser, and single format retry as the original collection. Table~\ref{tab:llm-repeats} summarizes them under the invalid-action coding. On the case-study suite, $79\%$ of the 152 agent-menu cells return the same action in all seven repeats; seven configurations are identical on every menu and twelve have a modal share of at least five of seven on every menu. Novelty varies across the repeats for six of the 19 configurations, and the same three configurations are accepted in every repeat. On the shifted suite the number accepted varies between one and three across repeats. Signatures built from single responses are therefore not stable objects for most configurations, although the accept or abstain outcome on the case-study suite was the same in every repeat.

\begin{table}[!t]
\centering\small
\setlength{\tabcolsep}{3.5pt}
\caption{Seven repeats of the 19 analyzed configurations on three eight-menu suites (152 agent-menu cells per suite). Columns: share of cells identical in all seven repeats; share with modal share at least five of seven; mean modal share; configurations whose novelty varies across repeats; number accepted per repeat; abstained-agent error over repeat-level signatures.}
\label{tab:llm-repeats}
\begin{tabular}{@{}lrrrrrr@{}}
\toprule
Suite & Ident. & $\ge5/7$ & Modal & Nov. & Acc. & Abst. \\
\midrule
Case study & 78.9\% & 93.4\% & 0.938 & 6 & 3 & 0.395 \\
Shifted, action & 80.3\% & 92.8\% & 0.938 & 8 & 1--3 & 0.321 \\
Unweighted & 80.3\% & 94.1\% & 0.942 & 5 & 1 & 0.358 \\
\bottomrule
\end{tabular}
\end{table}

These repeats have two limitations. First, the seven repeats of a cell were sent close together, within a median span of two seconds in a single 29-minute run, and not in randomized blocks. They therefore cannot reveal drift within a day or across days, and they may overstate stability if a provider serves consecutive identical requests alike. The longer-horizon evidence is the comparison with the original collection three months earlier: the original response matches the modal response in the follow-up in $86\%$ of the case-study cells, and the whole eight-menu signature is reproduced for 6 of the 19 configurations. Second, the deterministic theory of the main text does not cover stochastic agents, and these repeats do not extend it; they describe how far the analyzed configurations depart from its assumption.

We report two further sets of calls separately from the primary 19-configuration evaluation. The eleven configurations that passed screening but had not completed the original collection were completed in a single pass: none is accepted, and their abstained error is $0.675$ with mean deployment regret $0.767$. The five step-by-step deliberator configurations were rerun with a 4,000-token response limit, which makes them different agents from those analyzed: three of the five are accepted on their modal signature with error $0.029$ (two are accepted in every repeat and four in at least one), the abstained error is $0.114$, and $55\%$ of their case-study cells are identical across repeats; over all five the error is $0.063$, against $0.061$ for the library mean.
\endgroup
\end{document}